%% file: main.tex
\pdfoutput=1
\documentclass{IEEEtaes}

\usepackage{color,array,amsthm}
\usepackage{graphicx}
\usepackage{amsmath,amssymb}
\usepackage{bm}
\usepackage{algorithm}
\usepackage{algorithmic}
\usepackage{tikz}
\usetikzlibrary{positioning,arrows.meta,fit,calc}

\jvol{XX}
\jnum{XX}
\jmonth{XXXXX}
\paper{1234567}
\pubyear{2026}
\doiinfo{TAES.2026.Doi Number}

\newtheorem{assumption}{Assumption}
\newtheorem{remark}{Remark}
\makeatletter
\def\ps@headings{\def\@oddhead{}\def\@evenhead{}\def\@oddfoot{\hfil{\rffont\thepage}\hfil}\let\@evenfoot\@oddfoot}
\def\ps@plain{\def\@oddhead{}\def\@evenhead{}\def\@oddfoot{\hfil{\rffont\thepage}\hfil}\let\@evenfoot\@oddfoot}
\makeatother
\newcommand{\discount}{\lambda_{\mathrm{d}}}
\newcommand{\netparam}{\bm{\omega}}
\newcommand{\modeset}{\mathcal{K}}
\newcommand{\paramset}[1]{\mathcal{X}_{#1}}
\DeclareMathOperator{\sat}{sat}
\DeclareMathOperator{\wrap}{wrap}
\newcommand{\cphis}{c_{\phi}}
\newcommand{\mode}[1]{q_{#1}}
\newcommand{\ourmethod}{HyLI}

\begin{document}

\title{Parameterized-Action Reinforcement Learning for Supervisory Control of a Multimodal Dynamic-Inversion Autopilot}

\author{İHSAN MERT MUHACIROĞLU}
\affil{Turkish Aerospace, İstanbul, Türkiye}

\author{ATAHAN CILAN}
\affil{Turkish Aerospace, İstanbul, Türkiye}

\author{EMRECAN ŞİRİN}
\affil{Turkish Aerospace, İstanbul, Türkiye}

\author{GÖKTUĞ İBRAHİM TAŞDÖŞEYENLER}
\affil{Istanbul Technical University, İstanbul, Türkiye\\Turkish Aerospace, İstanbul, Türkiye}

\author{ÜMİT CAN BEKAR}
\affil{Turkish Aerospace, İstanbul, Türkiye}

\corresp{{\itshape (Corresponding author: İhsan Mert Muhacıroğlu.)}}

\authoraddress{İhsan Mert Muhacıroğlu, Atahan Cilan, Emrecan Şirin, and Ümit Can Bekar are with Turkish Aerospace, İstanbul, Türkiye (e-mail: \href{mailto:ihsanmert.muhaciroglu1@tai.com.tr}{ihsanmert.muhaciroglu1@tai.com.tr}). Göktuğ İbrahim Taşdöşeyenler is with Istanbul Technical University, İstanbul, Türkiye, and also with Turkish Aerospace, İstanbul, Türkiye.}

\markboth{MUHACIROĞLU ET AL.}{PARAMETERIZED-ACTION RL FOR SUPERVISORY AUTOPILOT CONTROL}
\maketitle

\begin{abstract}
Maneuvering a fixed-wing aircraft through a multimodal autopilot requires decisions that combine a discrete maneuver mode with continuous set points, whereas reinforcement learning (RL) studies on aircraft typically use either a discrete maneuver library or continuous control-surface commands. This article formulates the supervisory control of such an autopilot as a parameterized-action Markov decision process. A learned supervisor selects a maneuver mode and its continuous inputs, and an autopilot built on nonlinear dynamic inversion executes them through the inner-loop control augmentation system of a high-fidelity six-degree-of-freedom jet trainer model. On this platform, seven tasks are defined: heading control, altitude control, and target tracking at five difficulty levels. Four parameterized-action RL algorithms from the literature are evaluated without modification or hyperparameter tuning: three model-free algorithms (the parameterized deep Q-network, hybrid proximal policy optimization, and hybrid action representation) and the model-based hybrid latent imagination (HyLI). A hand-designed expert supervisor serves as a reference. With less than a third of the interaction budget of the model-free algorithms, HyLI reaches the level of the expert supervisor in aggregate and exceeds its return on heading control, and all 35 of its training runs exceed a constant-mode hold policy. The learned supervisors use controllers that the expert supervisor leaves unused, including the direct inner-loop controller on the demanding tracking tasks, and rely on frequent controller switching; holding-time constraints during training are therefore the next step.
\end{abstract}


\input{sections/01_introduction}
\input{sections/02_related_work}
\input{sections/03_problem_formulation}
\input{sections/04_autopilot_bank}
\input{sections/05_algorithms}
\input{sections/06_experimental_setup}
\input{sections/07_results}
\input{sections/08_discussion}
\input{sections/09_conclusion}

\input{sections/10_appendix}

\section*{DATA AVAILABILITY}
The flight dynamics model and the experimental data are proprietary and cannot be released. The tasks, the autopilot interface, the reward, the scenario generation, and the evaluation protocol are specified in this article so that they can be re-implemented on another aircraft model.

\section*{ACKNOWLEDGMENT}
The authors thank the providers of the jet trainer flight dynamics model used in this study. The authors used Claude (Anthropic) to assist with the evaluation and plotting scripts and with drafting and language editing of all sections of the manuscript. All AI-assisted content was reviewed and verified by the authors, who take full responsibility for the content of this article.

\bibliographystyle{IEEEtaes}
\bibliography{references}

\end{document}

%% file: sections/01_introduction.tex
\section{INTRODUCTION}\label{sec:intro}

A{\scshape utonomous} execution of agile maneuvers is a central capability for advanced jet trainers and unmanned combat air vehicles, and it is also the stepping stone from pilot assistance toward full autonomy. A maneuver is not a single set point: it is a sequence of flight regimes, each entered at the right moment and parameterized by the right references. Classical multimodal control architectures capture this structure by decomposing agile flight into maneuver modes, each realized by a dedicated controller and sequenced by a hand-designed mode logic~\cite{ure2012autonomous}. Optimization-based maneuver-decision methods select from a predefined maneuver library and pass the selection to conventional autopilots~\cite{duan2023autonomous}. Both approaches are interpretable and verifiable, but the switching logic and the maneuver parameters must be designed by hand.

Reinforcement learning (RL) removes this design burden by learning decisions from interaction. In aircraft control, RL policies have been trained to command control surfaces for attitude tracking~\cite{bohn2024data,chowdhury2024interchangeable,lee2024control}, aerobatic maneuvers~\cite{clarke2020deep,cilan2026perfecting}, and stall recovery~\cite{jiang2023safely}. Learning at the actuator level, however, is sample-intensive, raises safety concerns during training~\cite{jiang2023safely}, and makes the physical meaning of learned maneuvers difficult to verify~\cite{duan2023autonomous}. At the decision level, hierarchical RL has produced strong air-combat agents~\cite{pope2023hierarchical,chai2023hierarchical,wang2024autonomous}, yet most maneuver-decision formulations either choose from a discrete library with fixed maneuver parameters or output continuous commands without mode structure~\cite{wang2024deep}. Neither form matches the native interface of a multimodal autopilot, in which every decision is a mode together with its continuous references.

This interface is exactly a parameterized action: a discrete action paired with a continuous parameter vector that depends on the discrete choice~\cite{masson2016reinforcement}. A family of algorithms addresses such parameterized-action Markov decision processes (PAMDPs), including the parameterized deep Q-network (P-DQN)~\cite{xiong2018parametrized}, hybrid proximal policy optimization (H-PPO)~\cite{fan2019hybrid}, and hybrid action representation (HyAR)~\cite{li2022hyar}. World-model agents of the Dreamer family have achieved high sample efficiency across diverse control domains by learning behaviors in the imagination of a learned model~\cite{hafner2020dream,hafner2025mastering}. Model-based methods have recently been extended to parameterized actions, either by planning with a learned model at every decision, as in dynamics learning and predictive control with parameterized actions (DLPA)~\cite{zhang2024model}, or by learning the hybrid policy entirely in imagination, as in hybrid latent imagination (HyLI)~\cite{cilan2026latent}. These methods have been evaluated mainly on game and robot-soccer benchmarks. To the best of our knowledge, they have not been compared on a flight-control problem with high-fidelity aircraft dynamics or combined with a model-based autopilot whose individual loops can be analyzed.

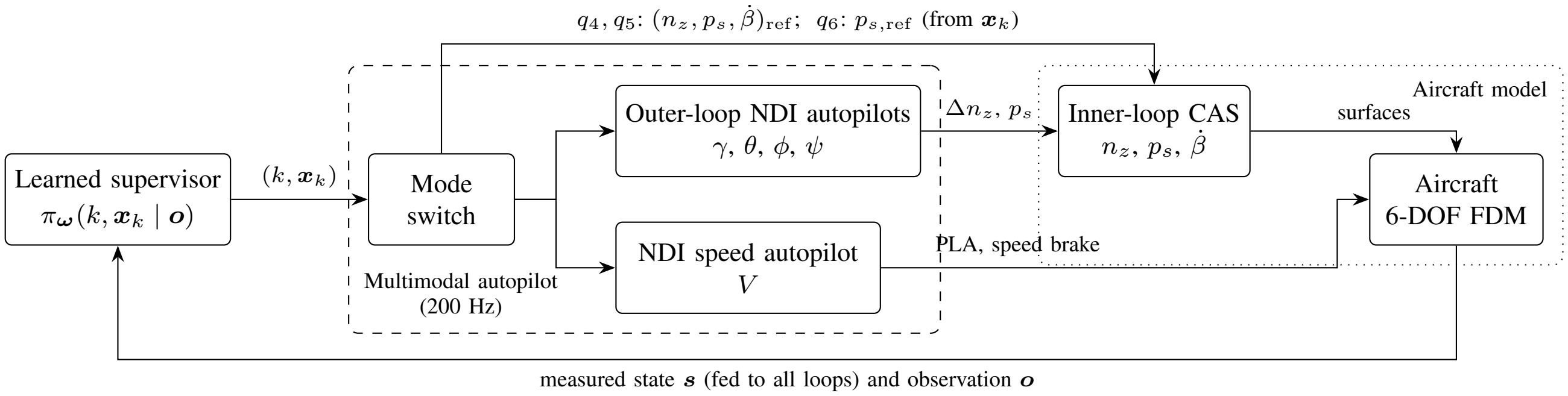
\begin{figure*}[t]
\centering
\input{figures/architecture}
\caption{Overall architecture. The learned supervisor selects a maneuver mode $k$ and its modal inputs $\bm{x}_k$. NDI outer loops convert the modal inputs into inner-loop references; in $\mode{4}$ and $\mode{5}$, and for the roll rate in $\mode{6}$, the supervisor commands the inner-loop references directly. CAS: control augmentation system; PLA: power lever angle. The inner-loop CAS is part of the aircraft model.}
\label{fig:architecture}
\end{figure*}

This article addresses that gap. A learned supervisor acts in the parameterized action space of a multimodal autopilot built on nonlinear dynamic inversion (NDI): at each decision step, it selects one of six maneuver modes and the continuous modal inputs of that mode, and the autopilot converts them into references for the inner-loop control augmentation system of a jet trainer model (Fig.~\ref{fig:architecture}). The supervisor thus reasons about maneuvers, while the control augmentation system stabilizes the aircraft. In most modes, the NDI outer loops regulate attitude and flight path; in the two modes that share the direct inner-loop controller, and for the roll rate in the roll mode, the supervisor commands the inner-loop references directly. On this platform, a suite of seven tasks is defined, which covers set-point control and target tracking with moderately agile targets; complete aerobatic maneuvers are left to future work. Four PAMDP algorithms from the literature, three model-free and one model-based, are evaluated on these tasks without modification of the algorithms and without hyperparameter tuning. This article proposes no new learning algorithm: its contributions are the problem formulation, the autopilot and its interface, the task suite, and the analysis of how the learned supervisors use the autopilot.

The main contributions of this article are as follows.
\begin{enumerate}
\def\labelenumi{\arabic{enumi})}
\item A PAMDP formulation of supervisory aircraft maneuvering on top of an NDI multimodal autopilot. The autopilot realizes the six maneuver modes of~\cite{ure2012autonomous} with five controllers and exposes their modal inputs as action parameters. In the modes that pass through $\theta = \pm 90^\circ$, where the Euler-angle-based outer loops are singular, the policy commands the inner-loop references directly.
\item A suite of seven tasks on a high-fidelity six-degree-of-freedom (6-DOF) jet trainer model: heading control, altitude control, and target tracking at five difficulty levels.
\item An evaluation of four PAMDP algorithms from the literature, the model-free P-DQN, H-PPO, and HyAR and the model-based \ourmethod~\cite{cilan2026latent}, in terms of final performance, reliability across seeds, sample efficiency, scaling with task difficulty, and learned mode usage, with a hand-designed expert supervisor as a reference. To the best of our knowledge, this is the first evaluation of parameterized-action RL algorithms, including a world-model agent, on high-fidelity aircraft dynamics.
\item An analysis of how the learned supervisors use the autopilot. It comprises bounded tracking of the supervisor's references within a mode under idealized inversion and time-scale separation, a minimum mode-holding time as a design guideline, the measured mode usage and switching rates, including the use of the direct inner-loop controller as a fast channel, and the cost of enforcing a minimum holding time after training.
\end{enumerate}

In the experiments, \ourmethod\ reaches the level of the expert supervisor in aggregate over the seven tasks with less than a third of the interaction budget of the model-free algorithms, and all of its training runs exceed the hold policy. It uses the direct inner-loop controller of the autopilot on the demanding tracking levels and relies on frequent controller switching, so that incorporating a holding-time constraint into training is the natural next step.

The remainder of this article is organized as follows. Section~\ref{sec:related} reviews related work. Section~\ref{sec:problem} formulates the problem and defines the benchmark tasks. Section~\ref{sec:bank} presents the multimodal autopilot, and Section~\ref{sec:algorithms} the learning algorithms. Section~\ref{sec:setup} describes the experimental setup, and Section~\ref{sec:results} reports the results. Section~\ref{sec:discussion} discusses the findings and limitations, and Section~\ref{sec:conclusion} concludes this article.

%% file: figures/architecture.tex
\begin{tikzpicture}[
  font=\footnotesize,
  >={Stealth[length=1.8mm]},
  blk/.style={draw, rounded corners=2pt, align=center, minimum height=1.0cm, inner sep=3pt},
  grp/.style={draw, dashed, rounded corners=3pt, inner sep=6pt},
  lbl/.style={font=\scriptsize, align=center},
]
\node[blk, minimum width=2.3cm] (sup) {Learned supervisor\\[1pt] $\pi_{\netparam}(k,\bm{x}_k \mid \bm{o})$};
\node[blk, right=1.5cm of sup, minimum width=1.6cm] (ml) {Mode\\ switch};
\node[blk, right=1.1cm of ml, yshift=0.75cm, minimum width=2.9cm] (ol) {Outer-loop NDI autopilots\\ $\gamma$, $\theta$, $\phi$, $\psi$};
\node[blk, right=1.1cm of ml, yshift=-0.75cm, minimum width=2.9cm] (sp) {NDI speed autopilot\\ $V$};
\node[blk, right=1.5cm of ol, minimum width=2.1cm] (il) {Inner-loop CAS\\ $n_z$, $p_s$, $\dot{\beta}$};
\node[blk, right=1.3cm of il, yshift=-0.75cm, minimum width=1.9cm] (ac) {Aircraft\\ 6-DOF FDM};

\node[grp, fit=(ml)(ol)(sp)] (bank) {};
\node[grp, dotted, fit=(il)(ac)] (fdm) {};
\node[lbl, anchor=north east] at ($(fdm.north east)+(-0.05,-0.05)$) {Aircraft model};
\node[lbl, anchor=south west] at ($(bank.south west)+(0.05,0.05)$) {Multimodal autopilot\\ (200~Hz)};

\draw[->] (sup) -- node[lbl, above]{$(k,\bm{x}_k)$} (ml);
\draw[->] (ml.east) -- ++(0.45,0) |- (ol.west);
\draw[->] (ml.east) -- ++(0.45,0) |- (sp.west);
\draw[->] (ol) -- node[lbl, above]{$\Delta n_{z}$, $p_{s}$} (il);
\draw[->] (ml.north) |- node[lbl, pos=0.75, above]{$\mode{4},\mode{5}$: $(n_z, p_s, \dot{\beta})_{\mathrm{ref}}$;\ \ $\mode{6}$: $p_{s,\mathrm{ref}}$ (from $\bm{x}_k$)} ($(il.north)+(0,0.45)$) -- (il.north);
\draw[->] (il.east) -| node[lbl, pos=0.3, above]{surfaces} (ac.north);
\draw[->] (sp.east) -| node[lbl, pos=0.15, above]{PLA, speed brake} ($(ac.west)+(-0.35,0)$) -- (ac.west);
\draw[->] (ac.south) -- ++(0,-1.25) -| node[lbl, pos=0.25, below]{measured state $\bm{s}$ (fed to all loops) and observation $\bm{o}$} (sup.south);
\end{tikzpicture}

%% file: sections/02_related_work.tex
\section{RELATED WORK}\label{sec:related}

\subsection{Reinforcement Learning for Aircraft Flight Control}
Model-free RL has been applied to the inner loop of fixed-wing aircraft, where the policy maps the flight state to control-surface commands. Bøhn et al.~\cite{bohn2024data} trained an attitude controller in simulation and validated it in field experiments on a small unmanned aircraft. Chowdhury and Keshmiri~\cite{chowdhury2024interchangeable} trained a recurrent proximal policy optimization (PPO) controller on an engineering-level 6-DOF model with dynamics randomization and flight-tested it on a different aircraft from the one used in training. Lee et al.~\cite{lee2024control} combined policy-gradient-based integral RL with an extended state observer for a morphing aircraft. For agile flight, Clarke and Hwang~\cite{clarke2020deep} learned aerobatic maneuvers over the nonlinear flight envelope without human demonstrations, Sever et al.~\cite{sever2024integrated} combined imitation learning and RL to obtain robust agile control from limited pilot data, and Cilan et al.~\cite{cilan2026perfecting} trained soft actor-critic agents to reproduce aerobatic maneuvers of a jet trainer from pilot-generated reference trajectories, with one policy per maneuver. Safety and the role of classical control have also been addressed: Jiang et al.~\cite{jiang2023safely} pretrained a stall-recovery policy offline from pilot data before online fine-tuning, and Jiao et al.~\cite{jiao2023aircraft} used RL to augment, rather than replace, a classical antiskid braking controller. Learning-based navigation for unmanned aerial vehicles has been reported in~\cite{azzam2024learning}, and a broad survey of RL in aviation is given in~\cite{razzaghi2022survey}. In most of these studies, the policy either acts at the actuator level or specializes to a single maneuver. The present work places the policy above an autopilot, so that one policy composes maneuvers from modes while stabilization remains with the control augmentation of the aircraft and the model-based outer loops, in the spirit of~\cite{jiao2023aircraft}.

\subsection{Maneuver Decision and Hierarchical Reinforcement Learning}
Maneuver decision has traditionally been posed as selection from a library. Duan et al.~\cite{duan2023autonomous} designed a library of offensive and defensive maneuvers executed by conventional autopilots and selected among them with an improved pigeon-inspired optimization of a game-theoretic objective. Hierarchical RL extends this idea with learned selection: in the AlphaDogfight Trials, a high-level policy selected among specialized low-level policies~\cite{pope2023hierarchical}; Chai et al.~\cite{chai2023hierarchical} proposed a hierarchical framework for 6-DOF unmanned combat air vehicles; and Wang et al.~\cite{wang2024autonomous} formulated autonomous attack decision-making with hierarchical virtual Bayesian RL. These architectures are related to the options framework~\cite{sutton1999between}, in which temporally extended actions are selected by a higher-level policy. As noted in the survey of~\cite{wang2024deep}, most air-combat formulations either select from a discrete maneuver set whose parameters are fixed or issue continuous commands without explicit mode structure. The present work keeps the mode structure and learns the continuous parameters of each mode jointly with its selection.

\subsection{Multimodal and Dynamic-Inversion-Based Flight Control}
Ure and Inalhan~\cite{ure2012autonomous} decomposed agile flight into maneuver modes, each characterized by constrained states, driven dynamics, and modal inputs, and sequenced them with a hand-designed mode logic within a flight planning framework. NDI is a natural choice for realizing such modes because it cancels the nonlinear dynamics with known kinematic and force terms and imposes desired error dynamics without gain scheduling~\cite{lane1988flight,enns1994dynamic}. Snell et al.~\cite{snell1992nonlinear} applied it to a supermaneuverable aircraft and exploited time-scale separation between fast and slow states, which also underlies the cascade used here. Switching among a family of controllers by a higher-level logic has also been studied as supervisory control~\cite{morse1996supervisory}, whose stability depends on how often the controllers are switched; dwell-time and average dwell-time conditions bound this frequency~\cite{hespanha1999stability,liberzon2003switching}. Maneuver automata compose trajectories of aircraft and other vehicles from trim primitives and transition maneuvers~\cite{frazzoli2005maneuver}. The present work keeps this model-based structure and replaces the hand-designed mode logic with a learned supervisor.

\subsection{Reinforcement Learning in Parameterized Action Spaces}
Masson et al.~\cite{masson2016reinforcement} introduced the PAMDP and learned discrete and continuous components alternately. Hausknecht and Stone~\cite{hausknecht2016deep} relaxed the parameterized action space into a continuous one and learned a policy in it with an actor--critic method. P-DQN~\cite{xiong2018parametrized} combines a deterministic parameter network with a Q-network over discrete actions, and multipass Q-networks~\cite{bester2019multipass} remove the dependence of each Q-value on the parameters of the other actions. H-PPO~\cite{fan2019hybrid} trains separate discrete and continuous actors that share a critic, and continuous--discrete policy optimization has also been used for hybrid control in robotics~\cite{neunert2020continuous}. HyAR~\cite{li2022hyar} learns a latent representation of the hybrid action space in which a continuous-action algorithm operates. These methods have been evaluated mainly on simulated games and robot soccer.

\subsection{Model-Based Reinforcement Learning and World Models}
Model-based RL improves sample efficiency by learning a predictive model of the environment. PlaNet~\cite{hafner2019learning} learned a latent dynamics model for planning, and the Dreamer agents learn behaviors entirely in the latent imagination of a recurrent state-space world model~\cite{hafner2020dream,hafner2021mastering}; DreamerV3 achieves strong performance across diverse domains with a single set of hyperparameters~\cite{hafner2025mastering}. For parameterized actions, DLPA~\cite{zhang2024model} learns a dynamics model conditioned on the parameterized action and plans with a model predictive path integral (MPPI) controller~\cite{williams2017information}, reporting higher sample efficiency than model-free PAMDP methods; its planner, however, evaluates many candidate action sequences at every decision. HyLI~\cite{cilan2026latent} instead learns a hybrid policy, with a categorical mode head and per-mode parameter heads, entirely in the latent imagination of a DreamerV3-style world model and acts with a single forward pass. On the PAMDP benchmarks of~\cite{li2022hyar}, it matched or exceeded the strongest model-free algorithm with fewer environment steps and selected actions about 67 times faster than DLPA. Neither approach has been studied on aircraft dynamics. Table~\ref{tab:related} positions the present work.

\begin{table*}[t]
\caption{Positioning With Respect to Related Work}
\label{tab:related}
\tablefont
\begin{tabular*}{\textwidth}{@{\extracolsep{\fill}}llllll@{}}
\hline
Work & Decision level & Action space & Low-level control & Learning & Dynamics model \\
\hline
\cite{bohn2024data,chowdhury2024interchangeable} & Inner loop & Continuous & Learned policy & Model-free RL & 6-DOF \\
\cite{cilan2026perfecting} & Maneuver tracking & Continuous & Learned policy & Model-free RL & 6-DOF \\
\cite{jiang2023safely} & Recovery & Continuous & Learned policy & Offline--online RL & Flight simulator \\
\cite{duan2023autonomous} & Maneuver selection & Discrete library & PID autopilot & Optimization & 6-DOF \\
\cite{pope2023hierarchical} & Policy selection & Discrete & Learned policies & Hierarchical RL & 6-DOF \\
\cite{ure2012autonomous} & Mode sequencing & Discrete modes & Model-based & None (mode logic) & Nonlinear aircraft \\
\cite{fan2019hybrid,li2022hyar,zhang2024model,cilan2026latent} & Generic & Parameterized & -- & PAMDP RL & Games, robot soccer \\
This work & Mode and parameters & Parameterized & NDI autopilot & Model-free and model-based & High-fidelity 6-DOF \\
\hline
\end{tabular*}
\end{table*}

%% file: sections/03_problem_formulation.tex
\section{PROBLEM FORMULATION}\label{sec:problem}

\subsection{Aircraft Model}
The aircraft is represented by a 6-DOF flight dynamics model (FDM) of a jet trainer that includes the aerodynamic and engine databases and an inner-loop control augmentation system (CAS). Its state is
\begin{equation}
\bm{s} = [\,x_N,\ y_E,\ h,\ V,\ \alpha,\ \beta,\ \phi,\ \theta,\ \psi,\ p,\ q,\ r\,]^{T},
\label{eq:state}
\end{equation}
where $(x_N, y_E, h)$ is the position, $V$ the true airspeed, $\alpha$ and $\beta$ the angles of attack and sideslip, $(\phi,\theta,\psi)$ the Euler angles, and $(p,q,r)$ the body angular rates; the flight-path angle is denoted by $\gamma$. Seen from the autopilot, the aircraft with its CAS is driven by
\begin{equation}
\dot{\bm{s}} = \bm{F}(\bm{s}, \bm{u}), \qquad \bm{u} = [\,n_{z,\mathrm{ref}},\ p_{s,\mathrm{ref}},\ \dot{\beta}_{\mathrm{ref}},\ \mathrm{PLA}\,]^{T},
\label{eq:eom}
\end{equation}
which collects the inner-loop references and the power lever angle (PLA). The FDM runs at 200~Hz and can be executed faster than real time for training. No wind, turbulence, or sensor noise is modeled, and the supervisor and the autopilot use the exact simulated states. The FDM is not publicly available; the task definitions, the autopilot interface, and the scenario generation are therefore specified in full so that the task suite can be re-implemented on another aircraft model, although the numerical results are specific to this model.

\subsection{Parameterized-Action MDP Formulation}
The supervisory problem is cast as a PAMDP $(\mathcal{S}, \mathcal{A}, P, r, \discount)$~\cite{masson2016reinforcement}. At each decision instant $t$, the supervisor receives an observation $\bm{o}_t$ of the closed-loop state and selects a discrete mode $k_t\in\modeset = \{1,\dots,6\}$, corresponding to $\mode{k}$, together with the continuous modal inputs $\bm{x}_{k_t}\in\paramset{k_t}$ of that mode (Section~\ref{sec:bank}), so that the action space is
\begin{equation}
\mathcal{A} = \bigcup_{k \in \modeset} \{ (k, \bm{x}_k) \mid \bm{x}_k \in \paramset{k} \}.
\label{eq:pamdp}
\end{equation}
The parameter spaces differ in dimension and meaning across modes, which makes the parameterized formulation a natural fit. The action is held constant over the decision period $\Delta t_{\mathrm{d}} = 0.2$~s, i.e., for 40 steps of the autopilot and the FDM at 200~Hz; $P$ therefore describes the transition of the closed loop over one decision period. The decision period is shorter than the outer-loop settling times, so that the supervisor can also update references within a mode. Mode changes are not restricted in the formulation: the switching behavior of the learned supervisors is measured and discussed in Section~\ref{sec:results}. The supervisor maximizes the expected discounted return
\begin{equation}
J(\pi) = \mathbb{E}_{\pi}\!\left[\sum_{t=0}^{N_{\mathrm{d}}-1}\discount^{\,t}\, r_t\right],
\label{eq:return}
\end{equation}
where $\discount\in(0,1)$ is the discount factor and $N_{\mathrm{d}}$ the number of decisions per episode; each algorithm in Section~\ref{sec:setup} uses its own published value of $\discount$. One environment step is one decision, i.e., 40 steps of the FDM.

\emph{Observation:} The observation combines a 16-dimensional aircraft block, a task-dependent error block, and a goal block that contains the tolerances against which the task is scored ($\varepsilon_\psi$, $\varepsilon_h$, $\varepsilon_V$ in the set-point tasks and $\chi_{\mathrm{c}}$, $R_{\mathrm{d}}$, $\varepsilon_R$ in the tracking tasks). The aircraft block contains $h$, $V$, $\theta$, $\phi$, $\psi$, $\gamma$, $\beta$, $\alpha$, $n_z$, $p$, $q$, $r$, the index of the active mode, and the most recent speed, pitch, and bank commands. The error blocks are defined with the tasks below; the observation has 23 dimensions in the set-point tasks and 31 in the tracking tasks. Every variable is scaled linearly to $[0,1]$ by its physical bounds; this includes the angles, and all angular errors are wrapped to $(-180^\circ, 180^\circ]$.

\emph{Reward:} All tasks use the same bounded, dense reward. For each error channel $i$ with error $e_i$, weight $w_i$, and scale $s_i$,
\begin{equation}
r_t = \frac{100\,\Delta t_{\mathrm{d}}}{T_{\mathrm{ep}}\,W}\left(\sum_{i} \frac{w_i}{1+|e_{i,t}|/s_i} + w_b I_t\right),
\label{eq:reward}
\end{equation}
where $I_t\in\{0,1\}$ indicates that the task's tolerance or tracking condition is satisfied, $w_b$ is its weight, and $W = \sum_i w_i + w_b = 10$ in every task. Each channel term equals $w_i$ at zero error and $w_i/2$ when $|e_i| = s_i$, so no hand-set bound on the error magnitude is needed, and the episode return lies between 0 and $100(1-\Delta t_{\mathrm{d}}/T_{\mathrm{ep}})\approx 100$ in every task, where $T_{\mathrm{ep}}$ is the episode duration defined below. Task success is evaluated from the tolerance and tracking conditions only, independently of the reward.

\emph{Termination:} An episode ends at its time limit $T_{\mathrm{ep}}$, which is treated as a truncation, or earlier when a safety boundary is crossed: a minimum altitude in all tasks, and a minimum or maximum range to the target in the tracking tasks. An episode of duration $T_{\mathrm{ep}}$ contains $N_{\mathrm{d}} = T_{\mathrm{ep}}/\Delta t_{\mathrm{d}} - 1$ decisions.

\subsection{Benchmark Tasks}\label{sec:tasks}
Seven tasks are defined on this platform (Tables~\ref{tab:tasks} and~\ref{tab:levels}). All share the action space~\eqref{eq:pamdp}, the autopilot, and the reward form~\eqref{eq:reward}, and differ in their objectives, initial conditions, and error terms. Each episode starts in wings-level trimmed flight at the sampled altitude, heading, and airspeed. The two set-point tasks can be solved with a small subset of the modes, as the expert supervisor of Section~\ref{sec:setup} shows, and test whether an algorithm discovers a simple mode sequence, whereas the higher tracking levels reward agile control and may benefit from more modes. The task set is modular and can be extended without changing the action interface.

\emph{Heading control (HC) and altitude control (AC):} The aircraft must acquire a new reference on one channel while holding the other two. With $e_\psi$, $e_h$, and $e_V$ the heading, altitude, and airspeed errors, the aircraft is in tolerance when $|e_\psi|\le\varepsilon_\psi$, $|e_h|\le\varepsilon_h$, and $|e_V|\le\varepsilon_V$ hold together; the error block of the observation contains $e_\psi$, $e_h$, $e_V$, and this flag. The initial altitude, heading, and airspeed are drawn uniformly from $[6000, 15000]$~ft, $[-180,180)^\circ$, and $[160, 230]$~m/s. In HC, the heading command is offset from the initial heading by $\pm U[20,90]^\circ$; in AC, the altitude command is offset by $\pm U[500,3000]$~ft and reflected if it would leave $[3000, 20000]$~ft. The airspeed command equals the airspeed after trim, i.e., the speed is to be held. An episode succeeds if it reaches its time limit and the aircraft is in tolerance for at least 90\% of the last 15~s. After the largest commanded changes, the episode lengths leave about 25~s in HC and 40~s in AC for holding the new reference.

\emph{Target tracking (TT-1 to TT-5):} The aircraft must keep a maneuvering target inside a tracking zone rather than at a point. With $\bm{l}$ the line-of-sight unit vector, $R$ the range, and $\chi = \angle(\bm{l},\bm{v})$ the off-boresight angle between the line of sight and the aircraft velocity $\bm{v}$, the target is in track when $\chi\le\chi_{\mathrm{c}}$ and $|R - R_{\mathrm{d}}|\le\varepsilon_R$, with $R_{\mathrm{d}} = 1500$~m. The zone keeps the objective learnable while still requiring coordinated lateral, vertical, and speed control. The ownship starts at an altitude and airspeed drawn from a small set per level and with a uniformly drawn heading. The target is placed at the initial range, at a bearing measured from the nose of the ownship, and at the initial altitude difference of the level, with random signs; it starts with the same speed as the ownship and a heading offset of the level (Table~\ref{tab:levels}). It is a kinematic point mass that flies coordinated turns ($\dot{\psi} = g\tan\phi/V$) within an envelope the jet trainer can follow: speed in $[140, 280]$~m/s, bank angle up to $45^\circ$, $|\gamma|\le 10^\circ$, altitude in $[1000, 9500]$~m, bank rate up to $10^\circ$/s, flight-path-angle rate up to $2^\circ$/s, and acceleration up to 3~m/s$^2$. After a straight segment of 3--6~s, it executes a random sequence of segments drawn from the maneuver set of the level, and on levels with reversals the turn direction flips with probability 0.5. The error block contains $\chi$, the azimuth and elevation errors of the line of sight, $R$, $R - R_{\mathrm{d}}$, $\dot{R}$, the altitude difference, the relative heading, flight-path angle, and turn rate of the target, the speed difference, and the in-track flag; the future maneuver plan of the target is not observed. The reward channels are $\chi$, $R - R_{\mathrm{d}}$, and the altitude difference with weights $(3, 2, 1)$, scales $(\chi_{\mathrm{c}}, \varepsilon_R, 150~\mathrm{m})$, and $w_b = 4$. An episode succeeds if it reaches its time limit and the fraction of decisions in track reaches the threshold of the level.

\begin{table}[t]
\caption{Set-Point Tasks}
\label{tab:tasks}
\tablefont
\setlength{\tabcolsep}{2pt}
\begin{tabular*}{\columnwidth}{@{\extracolsep{\fill}}lll@{}}
\hline
 & HC & AC \\
\hline
Episode length $T_{\mathrm{ep}}$ & 60~s & 75~s \\
Command step & $\pm[20,90]^\circ$ & $\pm[500,3000]$~ft \\
$(\varepsilon_\psi,\varepsilon_h,\varepsilon_V)$ & $5^\circ$, 60~m, 15~m/s & $5^\circ$, 30~m, 15~m/s \\
Scales $(s_\psi,s_h,s_V)$ & $10^\circ$, 60~m, 10~m/s & $5^\circ$, 60~m, 10~m/s \\
Weights $(w_\psi,w_h,w_V,w_b)$ & 4, 2, 1, 3 & 2, 4, 1, 3 \\
Early termination & $h < 1000$~ft & $h < 1000$~ft \\
\hline
\end{tabular*}
\end{table}

\begin{table*}[t]
\caption{Target-Tracking Levels (Nominal Difficulty Increases From TT-1 to TT-5)}
\label{tab:levels}
\tablefont
\begin{tabular*}{\textwidth}{@{\extracolsep{\fill}}llllll@{}}
\hline
 & TT-1 & TT-2 & TT-3 & TT-4 & TT-5 \\
\hline
Episode length $T_{\mathrm{ep}}$ & 60~s & 75~s & 90~s & 100~s & 120~s \\
Ownship initial altitude (kft) & 10 & 8, 10, 12 & 10 & 8, 10, 14 & 6, 10, 15 \\
Ownship initial airspeed (m/s) & 180 & 170, 180, 190 & 180 & 170, 190, 210 & 160, 190, 220 \\
Initial target range (km) & 1.2--2.5 & 1.2--2.8 & 1.2--2.8 & 1.0--3.0 & 1.0--3.5 \\
Initial target bearing & $\pm(5$--$20)^\circ$ & $\pm(0$--$20)^\circ$ & $\pm(0$--$30)^\circ$ & $\pm(0$--$40)^\circ$ & $\pm(0$--$60)^\circ$ \\
Initial altitude difference & 0 & $\pm(150$--$500)$~m & $\pm(0$--$200)$~m & $\pm(100$--$500)$~m & $\pm(200$--$800)$~m \\
Target heading offset & $\pm(0$--$5)^\circ$ & $\pm(0$--$10)^\circ$ & $\pm(0$--$20)^\circ$ & $\pm(0$--$30)^\circ$ & $\pm(0$--$45)^\circ$ \\
Target maneuvers & Straight & Straight, climb & Straight, turn, speed & \begin{tabular}[t]{@{}l@{}}Turn, climb,\\ turn+climb, speed\end{tabular} & \begin{tabular}[t]{@{}l@{}}Turn, climb,\\ turn+climb, speed\end{tabular} \\
Segment duration & 20--30~s & 15--30~s & 10--25~s & 8--20~s & 5--12~s \\
Target bank / flight-path angle & -- & -- / 3--6$^\circ$ & 15--30$^\circ$ / -- & 20--35$^\circ$ / 3--8$^\circ$ & 30--45$^\circ$ / 5--10$^\circ$ \\
Speed change per segment & -- & -- & 10--30~m/s & 15--40~m/s & 20--50~m/s \\
Turn reversals & No & No & Yes & Yes & Yes \\
Zone $\chi_{\mathrm{c}}$ / $\varepsilon_R$ & $15^\circ$ / 600~m & $15^\circ$ / 600~m & $12^\circ$ / 500~m & $12^\circ$ / 500~m & $10^\circ$ / 400~m \\
Success: in-track fraction & $\ge 60\%$ & $\ge 60\%$ & $\ge 60\%$ & $\ge 50\%$ & $\ge 50\%$ \\
Early termination: $R >$ & 6~km & 6~km & 6~km & 7~km & 8~km \\
\multicolumn{6}{@{}l}{All levels also terminate when $R < 200$~m or $h < 200$~ft.} \\
\hline
\end{tabular*}
\end{table*}

%% file: sections/04_autopilot_bank.tex
\section{MULTIMODAL DYNAMIC-INVERSION AUTOPILOT}\label{sec:bank}

The supervisor does not command the control surfaces. It acts on a multimodal autopilot that realizes the six maneuver modes $\mode{1},\dots,\mode{6}$ of the multimodal control framework in~\cite{ure2012autonomous} with five controllers: the longitudinal-loop mode $\mode{4}$ and the pitch--yaw transition $\mode{5}$ are both realized by direct access to the inner-loop references and therefore by the same controller. The autopilot is a two-level cascade (Fig.~\ref{fig:architecture}). The baseline inner-loop CAS of the aircraft model tracks references for the normal load factor $n_z$, the stability-axis roll rate $p_s$, and the sideslip rate $\dot{\beta}$; it is stable and provides disturbance rejection. On top of it, outer-loop autopilots designed by NDI convert the modal inputs selected by the supervisor into inner-loop references, and a speed autopilot commands the PLA. All loops run at the 200-Hz rate of the FDM; the autopilot limits are listed in Appendix~B.

\subsection{Dynamic Inversion Principle}
Each outer loop regulates a variable $\bm{\xi}$ whose dynamics are affine in the loop input $\bm{u}$,
\begin{equation}
\dot{\bm{\xi}} = \bm{a}(\bm{\xi}) + \bm{B}(\bm{\xi})\,\bm{u},
\label{eq:ndi_plant}
\end{equation}
with $\bm{B}(\bm{\xi})$ invertible in the operating region. The inversion law
\begin{equation}
\bm{u} = \bm{B}^{-1}(\bm{\xi})\bigl(\bm{\nu} - \bm{a}(\bm{\xi})\bigr)
\label{eq:ndi_law}
\end{equation}
cancels the known dynamics so that $\dot{\bm{\xi}} = \bm{\nu}$, and the virtual control imposes decoupled first-order error dynamics~\cite{lane1988flight,enns1994dynamic},
\begin{equation}
\nu_i = \frac{\xi_{i,\mathrm{ref}} - \xi_i}{\tau_i},
\label{eq:ndi_virtual}
\end{equation}
where $\tau_i>0$ is the desired time constant of channel $i$. In all outer loops, $\bm{a}$ and $\bm{B}$ consist of kinematic and point-mass force terms~\cite{stevens2015aircraft} that are evaluated online from the measured state; the dependence on the flight condition is thus handled by the inversion itself, and no gain scheduling is needed. Following the time-scale separation principle of~\cite{snell1992nonlinear}, the outer loops treat the inner-loop references as instantaneously achieved (Assumption~\ref{as:timescale}).

\subsection{Outer-Loop Autopilots}
\subsubsection{Flight-Path-Angle Autopilot}
With $\beta\approx 0$, the force balance normal to the velocity vector and the definition of the load factor are
\begin{equation}
\begin{split}
mV\dot{\gamma} &= (L + T\sin\alpha)\cos\phi - mg\cos\gamma,\\
n_z &= \frac{L + T\sin\alpha}{mg},
\end{split}
\label{eq:gamma_dyn}
\end{equation}
where $m$ is the mass, $V$ the true airspeed, $L$ the lift, and $T$ the thrust. Imposing $\dot{\gamma} = (\gamma_{\mathrm{ref}} - \gamma)/\tau_\gamma$ as in~\eqref{eq:ndi_virtual} and solving~\eqref{eq:gamma_dyn} for $n_z$ yields the load-factor increment with respect to 1~g that is added to the inner-loop reference,
\begin{equation}
\Delta n_{z,\mathrm{cmd}} = \sat_{[-4,\,7]}\!\left(
\frac{\dfrac{V}{g}\,\dfrac{\gamma_{\mathrm{ref}} - \gamma}{\tau_\gamma} + \cos\gamma}{\cphis} - 1\right),
\label{eq:gamma_law}
\end{equation}
where $\cphis$ is the cosine of the bank angle with singularity protection, defined in~\eqref{eq:cphi_safe} of Appendix~A. The inner-loop reference is $n_{z,\mathrm{ref}} = 1 + \Delta n_{z,\mathrm{cmd}}$, so the saturation limits it to $[-3, 8]$~g; in $\mode{4}$ and $\mode{5}$, the supervisor commands $n_{z,\mathrm{ref}}$ directly within the same limits.

\subsubsection{Pitch-Attitude Autopilot}
In the lateral-loop maneuver ($\mode{3}$), the vertical channel is regulated through the pitch angle. A proportional--integral--derivative (PID) law generates the desired pitch rate, $\dot{\theta}_{\mathrm{cmd}} = \mathrm{PID}(\theta_{\mathrm{ref}} - \theta)$, which is converted into a body pitch-rate command by inverting the Euler kinematics,
\begin{equation}
q_{\mathrm{cmd}} = \frac{\dot{\theta}_{\mathrm{cmd}} + r\sin\phi}{\cphis}.
\label{eq:theta_law}
\end{equation}
The pitch-rate command is converted into the load-factor reference through the wind-axis relation $n_z \approx (V/g)(q - \dot{\alpha}) + \cos\theta\cos\phi$, which holds for small sideslip and angles of attack at any bank angle (Appendix~A); the integral action of the PID law removes the remaining steady-state error. In a level coordinated turn, this relation yields $n_z = 1/\cos\phi$, so the turn-induced part of $q_{\mathrm{cmd}}$ is not counted twice.

\subsubsection{Roll-Attitude and Heading Autopilots}
The roll channel tracks a desired bank angle $\phi_{\mathrm{des}}$ with a proportional--integral (PI) law on the wrapped error and inverts the Euler kinematics $\dot{\phi} = p + (q\sin\phi + r\cos\phi)\tan\theta$,
\begin{equation}
p_{\mathrm{cmd}} = \mathrm{PI}\bigl(\wrap(\phi_{\mathrm{des}} - \phi)\bigr) - (q\sin\phi + r\cos\phi)\tan\theta,
\label{eq:roll_law}
\end{equation}
where $\wrap(\cdot)$ maps an angle to $(-\pi,\pi]$. The command is applied as the stability-axis roll-rate reference of the inner loop; since $p_s = p\cos\alpha + r\sin\alpha$~\cite{stevens2015aircraft}, the two coincide closely at the moderate angles of attack of the modes in which this law is active. In $\mode{1}$ and $\mode{2}$, $\phi_{\mathrm{des}}$ is the commanded bank angle $\phi_{\mathrm{cmd}}$. In $\mode{3}$, it is produced by the heading autopilot from the coordinated-turn relation $\dot{\psi} = (g/V)\tan\phi$,
\begin{equation}
\begin{split}
\phi_{\mathrm{des}} &= \arctan\!\left(\frac{V}{g}\,\frac{\wrap(\psi_{\mathrm{ref}} - \psi)}{\tau_\psi}\right),\\
\psi_{\mathrm{ref}}(t) &= \psi(t_0) + \int_{t_0}^{t}\dot{\psi}_{\mathrm{ref}}(\varsigma)\,d\varsigma,
\end{split}
\label{eq:heading_law}
\end{equation}
where the modal input is the heading rate $\dot{\psi}_{\mathrm{ref}}$ and $t_0$ is the instant of mode entry. Initializing the reference integrator with the current heading removes the reference step at mode entry and provides bumpless transfer for this channel.

\subsubsection{Speed Autopilot}
The speed autopilot inverts the force balance along the velocity vector with the desired dynamics $\dot{V} = (V_{\mathrm{ref}} - V)/\tau_V$, limited to $\pm 10$~m/s$^2$. The required thrust is converted into a feedforward PLA by inverting the engine database, an authority-limited integrator removes the steady-state error, and the speed brake is deployed when $V_{\mathrm{ref}} < V$ (Appendix~A). The speed autopilot is available in every mode.

\subsection{Maneuver Modes and Modal Inputs}
Table~\ref{tab:modes} lists the five controllers, the loops that are active in each, and the modal inputs that form the continuous parameter vector $\bm{x}_k$ of the supervisor's action, together with their bounds. Modal inputs that a mode does not expose to the supervisor, such as $V_{\mathrm{ref}}$ in $\mode{4}$--$\mode{6}$, keep their most recently commanded values. In $\mode{4}$ and $\mode{5}$, the attitude and flight-path outer loops are bypassed and the supervisor commands the inner-loop references directly; the speed autopilot remains active. These maneuvers traverse pitch attitudes near $\pm 90^\circ$, where the roll law~\eqref{eq:roll_law} becomes singular through $\tan\theta$, the Euler angles $\phi$ and $\psi$ become ill-defined, and the design envelope of the outer loops is exceeded; the pitch and flight-path laws~\eqref{eq:theta_law} and~\eqref{eq:gamma_law} divide by $\cos\phi$ and are therefore discontinuous at $|\phi| = 90^\circ$ despite the protection of Appendix~A. The learned policy therefore supplies the guidance in particular in the regime where the model-based outer loops are not valid. In the framework of~\cite{ure2012autonomous}, the two maneuvers differ in how the references are used: the longitudinal loop is driven mainly through $n_z$, whereas the pitch--yaw transition also uses the lateral--directional references to change heading while pitching. With direct access to the same three references, this distinction is a matter of the commanded values, which the supervisor chooses; selecting $\mode{4}$ or $\mode{5}$ therefore activates the same controller with the same interface. $\mode{1}$ and $\mode{2}$, in contrast, share their loops but differ in their interface, since $\mode{1}$ fixes $\gamma_{\mathrm{ref}} = 0$ and exposes only $V_{\mathrm{ref}}$; they are counted as two controllers. The action space of the supervisor keeps the six discrete actions of the framework, so that two of them map to this controller and differ only in the parameter values that the policy produces for them. In the analysis of Section~\ref{sec:results}, $\mode{4}$ and $\mode{5}$ are reported together. Apart from the load-factor saturation in~\eqref{eq:gamma_law}, the autopilot does not limit its references; the bounds of each parameter space $\paramset{k}$ in Table~\ref{tab:modes} are therefore defined at the supervisor level, as the limits of the autopilot interface. They were chosen wide so as not to restrict the supervisor: parts of the ranges cannot be flown by the aircraft, for example $\dot{\psi}_{\mathrm{ref}}$ above about $22^\circ$/s at 200~m/s under the 8-g limit or $V_{\mathrm{ref}}$ near its upper bound, or lie outside the validity region of Assumption~\ref{as:validity}, and avoiding them is left to the learned policy.

\begin{table}[t]
\caption{Controllers of the Multimodal Autopilot, Maneuver Modes, Active Loops, and Supervisor Parameters}
\label{tab:modes}
\tablefont
\setlength{\tabcolsep}{2.5pt}
\begin{tabular}{@{}c>{\raggedright\arraybackslash}p{0.21\columnwidth}>{\raggedright\arraybackslash}p{0.20\columnwidth}>{\raggedright\arraybackslash}p{0.44\columnwidth}@{}}
\hline
Mode & Maneuver~\cite{ure2012autonomous} & Active loops & Parameters $\bm{x}_k$ (bounds) \\
\hline
$\mode{1}$ & Level flight & $\gamma$ ($\gamma_{\mathrm{ref}}=0$), $\phi$, $V$ & $V_{\mathrm{ref}}\in[100,500]$~m/s \\
$\mode{2}$ & Climb/descent & $\gamma$, $\phi$, $V$ & $V_{\mathrm{ref}}$, $\gamma_{\mathrm{ref}}\in\pm90^\circ$, $\phi_{\mathrm{cmd}}\in\pm180^\circ$ \\
$\mode{3}$ & Lateral loop & $\theta$, $\psi\!\rightarrow\!\phi$, $V$ & $V_{\mathrm{ref}}$, $\theta_{\mathrm{ref}}\in\pm90^\circ$, $\dot{\psi}_{\mathrm{ref}}\in\pm90^\circ$/s \\
$\mode{4}$, $\mode{5}$ & Longitudinal loop; pitch--yaw transition & Inner loop (direct), $V$ & $n_{z,\mathrm{ref}}\in[-3,8]$~g, $p_{s,\mathrm{ref}}\in\pm490^\circ$/s, $\dot{\beta}_{\mathrm{ref}}\in\pm30^\circ$/s (separate values for $\mode{4}$ and $\mode{5}$) \\
$\mode{6}$ & Roll & $\gamma$, inner-loop $p_s$, $V$ & $p_{s,\mathrm{ref}}\in\pm180^\circ$/s \\
\hline
\end{tabular}
\end{table}

\subsection{Closed-Loop Behavior Under Supervisory Switching}
The supervisor changes the active mode and its references at discrete decision instants and holds them constant in between. The following assumptions delimit the region in which the autopilot behaves as designed.

\begin{assumption}[Time-scale separation]\label{as:timescale}
The inner loop tracks its references with a bandwidth sufficiently higher than that of the outer loops, and the roll-attitude loop is faster than the heading loop, so that the faster dynamics can be neglected in the design of the slower loops~\cite{snell1992nonlinear}.
\end{assumption}

\begin{assumption}[Validity region]\label{as:validity}
The terms inverted in~\eqref{eq:ndi_law} are evaluated exactly from measured states, no saturation is active, $|\cos\phi| > 0.1$, and $\theta$ is bounded away from $\pm 90^\circ$.
\end{assumption}

\begin{remark}[Tracking within a mode]\label{prop:tracking}
Let Assumptions~\ref{as:timescale} and~\ref{as:validity} hold on $[t_0, t_1]$, and let a proportional NDI channel ($\gamma$ or $\psi$) be active with a piecewise-constant reference $\xi_{\mathrm{ref}}(t)\in[\underline{\xi},\overline{\xi}]$. Substituting~\eqref{eq:ndi_law} and~\eqref{eq:ndi_virtual} into~\eqref{eq:ndi_plant} gives $\dot{\xi} = (\xi_{\mathrm{ref}} - \xi)/\tau$, whose solution is
$\xi(t) = e^{-(t-t_0)/\tau}\xi(t_0) + \int_{t_0}^{t}\tau^{-1}e^{-(t-\varsigma)/\tau}\xi_{\mathrm{ref}}(\varsigma)\,d\varsigma$. Hence,
\begin{enumerate}
\def\labelenumi{\roman{enumi})}
\item for a constant reference, $\xi(t) - \xi_{\mathrm{ref}} = \bigl(\xi(t_0) - \xi_{\mathrm{ref}}\bigr)e^{-(t-t_0)/\tau}$, so the error falls below $e^{-4} < 2\%$ of its initial value after $4\tau$;
\item for arbitrary update instants, the two weights are nonnegative and sum to one, so $\xi(t)$ remains in $[\min\{\xi(t_0),\underline{\xi}\},\,\max\{\xi(t_0),\overline{\xi}\}]$ for all $t\in[t_0,t_1]$.
\end{enumerate}
\end{remark}

Part ii) holds regardless of how often the supervisor updates the reference within a mode. For the heading channel, a nonzero modal input $\dot{\psi}_{\mathrm{ref}}$ makes $\psi_{\mathrm{ref}}$ a ramp rather than a piecewise-constant signal; the remark then applies to this channel only while $\dot{\psi}_{\mathrm{ref}} = 0$, and a ramp is tracked with the steady-state lag $\tau_\psi\dot{\psi}_{\mathrm{ref}}$. For the channels with integral action ($V$, $\theta$, and $\phi$), the error dynamics are linear and their gains place the closed-loop roots in the open left half-plane, so boundedness follows from bounded-input bounded-output stability; the authority limit of the speed integrator keeps its state bounded as well.

\begin{remark}\label{rem:switching}
Remark~\ref{prop:tracking} concerns the variables of the active loop. When the mode changes, the newly active loop starts from the state left by the previous one; exponential convergence holds from any initial condition inside the validity region, and the heading reference is initialized as in~\eqref{eq:heading_law}. Switching among individually stable loops can still produce undesirable transients if it is too frequent~\cite{liberzon2003switching}. As a design guideline, we therefore adopt the minimum mode-holding time $\tau_{\mathrm{dw}} = 4\max_i \tau_i$, with the maximum taken over the outer-loop time constants, which allows each loop to settle as in part i). This guideline is a heuristic counterpart of the dwell-time conditions for switched systems~\cite{morse1996supervisory,hespanha1999stability}, which are not verified here; it applies to the loops that regulate an outer variable, whereas in $\mode{4}$--$\mode{6}$ the outer variables integrate the commanded inner-loop references.
\end{remark}

The supervisors are trained without this constraint; Section~\ref{sec:results} reports their realized switching rates and the cost of enforcing a minimum holding time. The guarantees above do not hold outside the validity region of Assumption~\ref{as:validity}. Three conditions are relevant:
\begin{itemize}
\item When the bank angle crosses $\pm 90^\circ$ with the flight-path-angle autopilot active, the sign change of $\cphis$ makes~\eqref{eq:gamma_law} discontinuous. This is the case in every roll of $\mode{6}$ through $\pm 90^\circ$ and in $\mode{2}$ with $|\phi_{\mathrm{cmd}}| > 90^\circ$: as $|\phi|$ approaches $90^\circ$, the load-factor reference rises to its upper limit of 8~g and then jumps to its lower limit of $-3$~g within a fraction of a second. Fading out the flight-path-angle loop above a bank-angle limit and holding the load-factor reference during the roll would remove this behavior, but it is not part of the autopilot used here.
\item Near $\theta = \pm 90^\circ$, the Euler kinematics are singular.
\item Because no reference prefilter or rate limiter is used, large reference steps saturate $\Delta n_{z,\mathrm{cmd}}$.
\end{itemize}
Avoiding or managing these conditions is part of what the supervisor must learn.

The individual loops have been verified in simulation; a Lyapunov-based proof for the complete cascade under switching is beyond the scope of this article (Section~\ref{sec:discussion}).

%% file: sections/05_algorithms.tex
\section{PARAMETERIZED-ACTION LEARNING ALGORITHMS}\label{sec:algorithms}

Four agents are trained in the PAMDP of Section~\ref{sec:problem}: three model-free agents and one model-based agent. All of them share the same action interface: each parameter vector $\bm{x}_k\in\mathbb{R}^{d_k}$ is produced in normalized form in $[-1,1]^{d_k}$ and mapped affinely to the bounds of $\paramset{k}$. Algorithms that generate parameters for every mode at once operate on the joint vector $\bm{x} = [\bm{x}_1^{T},\dots,\bm{x}_6^{T}]^{T}$, of which only the component $\bm{x}_k$ of the selected mode is applied. Observations are denoted by $\bm{o}$ and network parameters by $\netparam$ with algorithm-specific subscripts.

\subsection{Model-Free Algorithms}
\subsubsection{P-DQN}
P-DQN~\cite{xiong2018parametrized} combines a deterministic parameter network $\bm{x}(\bm{o};\netparam_x)$, which outputs the joint parameter vector, with a Q-network $Q(\bm{o}, k, \bm{x};\netparam_Q)$ over the discrete modes. The mode is selected as
\begin{equation}
k_t = \arg\max_{k\in\modeset} Q\bigl(\bm{o}_t, k, \bm{x}(\bm{o}_t;\netparam_x);\netparam_Q\bigr),
\label{eq:pdqn_act}
\end{equation}
with exploration noise added during training. The Q-network minimizes the temporal-difference error with the target
\begin{equation}
y_t = r_t + \discount \max_{k\in\modeset} Q\bigl(\bm{o}_{t+1}, k, \bm{x}(\bm{o}_{t+1};\netparam_x);\netparam_Q^{-}\bigr),
\label{eq:pdqn_target}
\end{equation}
where $\netparam_Q^{-}$ denotes target-network parameters, and the parameter network maximizes $\sum_{k} Q(\bm{o}_t, k, \bm{x}(\bm{o}_t;\netparam_x);\netparam_Q)$. Because each Q-value receives the parameters of all modes, the multipass variant of~\cite{bester2019multipass} removes this coupling; it is not used here.

\subsubsection{H-PPO}
H-PPO~\cite{fan2019hybrid} uses a categorical discrete actor $\pi^{d}(k\mid\bm{o};\netparam_d)$, a Gaussian continuous actor $\pi^{c}(\bm{x}\mid\bm{o};\netparam_c)$, and a shared critic $v(\bm{o};\netparam_v)$. Each actor maximizes the clipped surrogate of PPO~\cite{schulman2017proximal},
\begin{equation}
L^{\mathrm{clip}} = \mathbb{E}_t\!\left[\min\!\bigl(\rho_t \hat{A}_t,\ \mathrm{clip}(\rho_t, 1-\epsilon_{\mathrm{clip}}, 1+\epsilon_{\mathrm{clip}})\hat{A}_t\bigr)\right],
\label{eq:ppo_clip}
\end{equation}
where $\rho_t$ is the probability ratio of the new and old policies for the executed mode $k_t$ (discrete actor) or for the executed parameters $\bm{x}_{k_t}$ (continuous actor), $\epsilon_{\mathrm{clip}}$ is the clipping range, and $\hat{A}_t$ is the generalized advantage estimate (GAE)~\cite{schulman2016high} computed with the shared critic.

\subsubsection{HyAR}
HyAR~\cite{li2022hyar} learns a latent space in which a continuous-action algorithm, here twin delayed deep deterministic policy gradient (TD3)~\cite{fujimoto2018addressing}, operates. Each mode has a learnable embedding $\bm{e}_k\in\mathbb{R}^{d_e}$, and a conditional variational autoencoder with encoder $\mathrm{Enc}(\bm{\zeta}\mid\bm{x}_k,\bm{o},\bm{e}_k)$ and decoder $\mathrm{Dec}(\bm{\zeta},\bm{o},\bm{e}_k)$ represents the parameters of each mode by a latent vector $\bm{\zeta}$. The latent policy outputs $(\hat{\bm{e}},\hat{\bm{\zeta}})$, which are decoded into a hybrid action as
\begin{equation}
k = \arg\min_{j\in\modeset}\lVert \hat{\bm{e}} - \bm{e}_j \rVert_2,\qquad
\bm{x}_k = \mathrm{Dec}(\hat{\bm{\zeta}},\bm{o},\bm{e}_k).
\label{eq:hyar_decode}
\end{equation}
The representation is trained with a reconstruction term, a Kullback--Leibler (KL) regularizer, and an auxiliary prediction of the transition, which makes the latent space semantically smooth with respect to the environment dynamics~\cite{li2022hyar}.

\subsection{Model-Based Algorithm: \ourmethod}

\ourmethod~\cite{cilan2026latent} learns its parameterized-action policy entirely in the latent imagination of a DreamerV3-style world model~\cite{hafner2020dream,hafner2025mastering} and selects an action with a single forward pass of its actor, without planning at decision time. The agent was introduced and analyzed on the standard PAMDP benchmarks in~\cite{cilan2026latent}; its formulation is summarized here as far as it is needed to interpret the results. The world model comprises a recurrent state-space model (RSSM), whose state $\bm{\sigma}_t = (\bm{b}_t, \bm{z}_t)$ consists of a deterministic recurrent state and a stochastic latent,
\begin{equation}
\begin{split}
\bm{b}_t &= f_{\netparam_m}(\bm{b}_{t-1}, \bm{z}_{t-1}, \tilde{\bm{a}}_{t-1}),\\
\bm{z}_t &\sim q_{\netparam_m}(\bm{z}_t \mid \bm{b}_t, \bm{o}_t),\qquad
\hat{\bm{z}}_t \sim p_{\netparam_m}(\hat{\bm{z}}_t \mid \bm{b}_t),
\end{split}
\label{eq:rssm}
\end{equation}
and heads that predict the observation, the reward, and episode continuation from $\bm{\sigma}_t$; $\netparam_m$ denotes the world-model parameters. The parameterized action enters the model through the hybrid embedding
\begin{equation}
\tilde{\bm{a}}_t = \bigl[\,\mathrm{onehot}(k_t)^{T},\ \bar{\bm{x}}_t^{T}\,\bigr]^{T},
\label{eq:hybrid_embed}
\end{equation}
where $\bar{\bm{x}}_t\in\mathbb{R}^{\sum_k d_k}$ contains $\bm{x}_{k_t}$ in the slot of the selected mode and zeros elsewhere; with the parameter dimensions $d_k = 1, 3, 3, 3, 3, 1$ of Table~\ref{tab:modes}, $\tilde{\bm{a}}_t$ has 20 dimensions. The actor is factorized into a categorical mode distribution and one Gaussian head per mode,
\begin{equation}
\pi_{\netparam_\pi}(k, \bm{x}_k \mid \bm{\sigma}_t) = \pi^{d}_{\netparam_\pi}(k \mid \bm{\sigma}_t)\,\pi^{c}_{\netparam_\pi}(\bm{x}_k \mid \bm{\sigma}_t, k),
\label{eq:hybrid_actor}
\end{equation}
where each mode has its own parameter head (sub-actor), so that the parameters of mode $k$ are trained only on the imagined steps in which $k$ is selected. The mode distribution mixes 1\% of a uniform distribution into its probabilities, and the standard deviation of each Gaussian head is bounded to $[0.1, 1]$ before a $\tanh$ squashing to $[-1,1]$. The actor and the critic $v_{\netparam_v}(\bm{\sigma}_t)$ are trained on trajectories of horizon $H = 15$ imagined by the world model, using the $\lambda$-return
\begin{equation}
R^{\lambda}_t = \hat{r}_t + \discount\,\hat{c}_t\bigl[(1-\lambda)\,v_{\netparam_v}(\bm{\sigma}_{t+1}) + \lambda R^{\lambda}_{t+1}\bigr],
\label{eq:lambda_return}
\end{equation}
where $\hat{r}_t$ and $\hat{c}_t$ are the predicted reward and continuation and $\lambda\in[0,1]$ is the return-mixing parameter. The two components of the action are trained with different gradient estimators. The discrete mode, through which the imagined dynamics are not differentiable, is trained with a score-function (REINFORCE) estimator on the normalized advantage; the continuous parameters are trained with reparameterized gradients of the $\lambda$-return that flow through the learned dynamics, with the one-hot mode input detached. The actor minimizes
\begin{equation}
\begin{split}
\mathcal{L}_{\pi} = &-\sum_t \mathrm{sg}\!\left(\frac{R^{\lambda}_t - v_{\netparam_v}(\bm{\sigma}_t)}{\max(1, S_{\mathrm{ret}})}\right)\log\pi^{d}_{\netparam_\pi}(k_t\mid\bm{\sigma}_t)\\
&-\sum_t \frac{R^{\lambda}_t}{\max(1, S_{\mathrm{ret}})} - \eta_d\sum_t\mathcal{H}\bigl[\pi^{d}_{\netparam_\pi}(\cdot\mid\bm{\sigma}_t)\bigr]\\
&- \eta_c\sum_t\mathcal{H}\bigl[\pi^{c}_{\netparam_\pi}(\cdot\mid\bm{\sigma}_t,k_t)\bigr],
\end{split}
\label{eq:actor_loss}
\end{equation}
with the stop-gradient operator $\mathrm{sg}(\cdot)$, the return scale $S_{\mathrm{ret}}$ given by the 5th--95th percentile range of the imagined returns, and separate entropy coefficients $\eta_d$ and $\eta_c$ for the two components~\cite{hafner2025mastering}. The world model follows DreamerV3: symlog-transformed inputs, two-hot reward and value targets, and KL balancing with free bits~\cite{hafner2025mastering}. A slowly updated copy of the critic regularizes the value targets. No mode-holding constraint is imposed during training.

Two further components were proposed in~\cite{cilan2026latent}: counterfactual mode evaluation, which evaluates every candidate mode with one model step at each imagined state and trains the mode head with an expected policy gradient instead of the score-function estimator, and success-window replay, which draws part of each training batch from windows that contain a success. Both target the sparse rewards and rare successes of the benchmarks in that study, and they are not used here, where all tasks have the dense reward~\eqref{eq:reward}; the auxiliary mode exploration and parameter regularization of~\cite{cilan2026latent} are not used either. The agent evaluated in this article is therefore the base configuration of \ourmethod\ defined by~\eqref{eq:rssm}--\eqref{eq:actor_loss}, with one set of hyperparameters for all seven tasks.

\subsection{Training Procedure}
Algorithm~\ref{alg:training} summarizes the interaction loop shared by all agents. The model-free agents update their networks from replay buffers (P-DQN, HyAR) or on-policy rollouts (H-PPO); the model-based agent updates its world model from replayed experience and trains the actor and critic in imagination.

\begin{algorithm}[t]
\caption{Interaction Loop Shared by All Agents}
\label{alg:training}
\begin{algorithmic}[1]
\WHILE{the budget of environment steps is not exhausted}
\STATE Reset the task environment and sample an initial condition
\FOR{$t = 0, \dots, N_{\mathrm{d}}-1$}
\STATE Select $(k_t, \bm{x}_{k_t})$ with the policy of the agent
\STATE Run mode $\mode{k_t}$ with modal inputs $\bm{x}_{k_t}$ for $\Delta t_{\mathrm{d}}$ at 200~Hz
\STATE Observe $r_t$ and $\bm{o}_{t+1}$, and store the transition
\STATE Update the agent if its update schedule is due (Table~\ref{tab:hyper})
\ENDFOR
\ENDWHILE
\end{algorithmic}
\end{algorithm}

%% file: sections/06_experimental_setup.tex
\section{EXPERIMENTAL SETUP}\label{sec:setup}

\subsection{Environment and Tasks}
All agents interact with the closed loop formed by the supervisor interface, the multimodal autopilot of Section~\ref{sec:bank}, and the FDM, on the seven tasks of Section~\mbox{\ref{sec:problem}-\ref{sec:tasks}}. Each agent is trained separately on each task, and all agents use the same decision period, observation, reward, and termination conditions on a given task.

\subsection{Agents and Implementation}
All four algorithms are used without modification and without hyperparameter tuning for this benchmark, so that none of them is given an advantage in tuning effort. P-DQN, H-PPO, and HyAR are taken from the public implementation released with HyAR~\cite{li2022hyar}, which contains all three, with the published hyperparameters for the original benchmarks (for P-DQN and HyAR, those of the benchmark task with the same interaction budget of $10^6$ steps), including their discount factors. \ourmethod\ is taken from the implementation of~\cite{cilan2026latent} in its base configuration (Section~\ref{sec:algorithms}) with its default hyperparameters, one set for all tasks. Table~\ref{tab:hyper} summarizes the settings. The model-free algorithms evaluate their policies with their released test routines, which are deterministic except for H-PPO: its test routine samples the mode and adds Gaussian noise to the parameters. Re-evaluating the H-PPO checkpoints with the most probable mode and the mean parameters changed the returns by at most 4 points and left the success rates at or below 0.2\%, so the released routine is kept.

DLPA~\cite{zhang2024model} was considered as a second model-based agent but is not included in the comparison because of its computational cost. Its planner evaluates a large population of candidate action sequences with the learned model at every decision step, and on our hardware it ran at about 0.5 environment steps per second (0.43 to 0.57 in seven pilot runs), 50 to 130 times slower than the model-free agents and about four times slower than \ourmethod\ in training throughput at their median rates. At the budget of \ourmethod, $3\times10^5$ steps, one DLPA run would take about 170~h, or about 240 GPU-days for the 35 runs of the benchmark, which was beyond our compute budget; a reduced comparison is left to future work.

The training budget is $10^6$ environment steps for the model-free agents and $3\times10^5$ steps for \ourmethod. The observation does not contain the integrator states of the autopilot or the maneuver plan of the target, so the tasks are partially observable; \ourmethod\ can integrate such information in its recurrent world model, whereas the model-free algorithms use feedforward networks as released. Observation standardization with running mean and variance, clipped at $\pm 10$, is a preprocessing option of the implementations rather than a hyperparameter of the algorithms. It is applied in \ourmethod\ and H-PPO; for H-PPO, a control experiment with and without it showed no difference in return (Section~\ref{sec:results}). It is disabled in P-DQN and HyAR: with a non-stationary normalization, the replayed observations are scaled with outdated statistics, and in a pilot run the value estimates of HyAR diverged to $10^3$--$10^6$, far above the bound $100\,\Delta t_{\mathrm{d}}/(T_{\mathrm{ep}}(1-\discount))$ implied by the reward scale, which is about 33 for $T_{\mathrm{ep}} = 60$~s and $\discount = 0.99$. All runs used identical workstations with one NVIDIA RTX A4000 GPU each.

\begin{table*}[t]
\caption{Hyperparameters of the Agents}
\label{tab:hyper}
\tablefont
\setlength{\tabcolsep}{3pt}
\begin{tabular}{@{}>{\raggedright\arraybackslash}p{0.15\textwidth}>{\raggedright\arraybackslash}p{0.17\textwidth}>{\raggedright\arraybackslash}p{0.17\textwidth}>{\raggedright\arraybackslash}p{0.2\textwidth}>{\raggedright\arraybackslash}p{0.25\textwidth}@{}}
\hline
Parameter & P-DQN & H-PPO & HyAR & \ourmethod \\
\hline
Environment steps & $10^6$ & $10^6$ & $10^6$ & $3\times10^5$ \\
Discount factor $\discount$ & 0.95 & 0.99 & 0.99 & 0.997 \\
Learning rates & Q: $10^{-3}$, parameters: $10^{-4}$ & Actor: $10^{-4}$, critic: $10^{-3}$ & Actor, critic: $3\times10^{-4}$; embedding: $10^{-4}$ & Model: $10^{-4}$; actor, critic: $3\times10^{-5}$ \\
Batch size / rollout & 128 & Rollout 50, minibatch 32 & 128 & $16\times64$ (sequences $\times$ length) \\
Replay buffer & $10^5$ & -- & $10^6$ & $10^6$ \\
Networks & $2\times256$ & $2\times256$ & $2\times256$ (TD3) & RSSM: 512 deterministic, $32\times32$ categorical; MLPs $2\times512$ \\
Observation standardization & No & Yes & No & Yes \\
Algorithm-specific & Target rate 0.01; Ornstein--Uhlenbeck noise & Clip $\epsilon_{\mathrm{clip}}=0.2$; GAE $\lambda_{\mathrm{GAE}}=0.95$ & $d_e = 6$, $\dim\bm{\zeta} = 6$; target rate 0.005 & $H=15$, $\lambda=0.95$, $\eta_d=\eta_c=3\times10^{-4}$; per-mode parameter heads; score-function mode gradient; update every 2 steps \\
\hline
\end{tabular}
\end{table*}

\subsection{Evaluation Protocol and Metrics}
Every agent is trained with five seeds per task (42, 1, 2, 3, and 4). During training, it is evaluated every $2\times10^4$ steps on a fixed set of ten scenarios. After training, and additionally at $10^5$, $3\times10^5$, and $5\times10^5$ steps, it is evaluated on a separate fixed set of 100 scenarios generated with fixed seeds by each task's sampler. All agents and the reference policies below see exactly the same 100 scenarios. During evaluation, \ourmethod\ selects the most probable mode and the mean parameters but samples the stochastic latent of the world model as in training.

The results are compared with three reference policies on the same scenarios. The \emph{expert supervisor} is written by hand with knowledge of the tasks and of the autopilot and represents the level that an expert-designed mode logic attains. It has no access to information beyond the observation of the learning agents. It uses only $\mode{1}$ and $\mode{2}$, switched with hysteresis, and sets their references with proportional laws on the observed errors: bank angle from the heading or line-of-sight azimuth error with a feedforward of the target turn rate, flight-path angle from the altitude error with a feedforward of the target flight-path angle, and speed from the range error and range rate. It is a practical reference level rather than an optimal controller, so a learned supervisor can exceed it; its gains are given in Appendix~C. The \emph{hold} policy always selects $\mode{1}$ at the initial airspeed and is a floor that any useful policy must exceed. The \emph{random} policy draws modes and parameters uniformly.

The following metrics are reported:
\begin{enumerate}
\def\labelenumi{\arabic{enumi})}
\item the episode return on the 100 scenarios, averaged over the seeds with a 95\% $t$-interval;
\item the success rate, pooled over the 500 episodes of the five seeds;
\item task metrics computed from the trajectories, independently of the reward, such as settling time and final errors in HC and AC, and the off-boresight angle, range error, and in-track fraction in the tracking tasks;
\item the rate of early terminations;
\item sample efficiency, i.e., the return at intermediate checkpoints and the first periodic evaluation (mean over seeds, unsmoothed) after which the return stays above the final periodic return of the best model-free agent on the same ten scenarios;
\item mode usage: the fraction of decisions per controller ($\mode{4}$ and $\mode{5}$ combined) and the number of changes of the discrete action per minute.
\end{enumerate}
For aggregation across tasks, the return is normalized per task as $(G - G_{\mathrm{random}})/(G_{\mathrm{expert}} - G_{\mathrm{random}})$, with $G$ the mean return, so that 0 corresponds to the random policy and 1 to the expert supervisor. Following~\cite{agarwal2021deep}, the interquartile mean (IQM) of the 35 seed--task scores is reported with stratified bootstrap confidence intervals (5000 resamples), together with the probability that a run of one agent outperforms a run of another on the same task (bootstrap interval with 3000 resamples). The statistical tests are two-sided. Comparisons with the expert supervisor on the same scenarios use the Wilcoxon signed-rank test over the 100 scenarios, and the parameter-head ablation uses it over paired seed--task results. Per-task differences between the algorithms are tested with Welch's $t$-tests over the five seed means and the Holm correction over the 21 agent--task comparisons; with five seeds and bimodal results for some agents, these tests are approximate. A run (one seed on one task) is counted as failed when its mean return is below that of the hold policy. All reported results use the final checkpoint of each run; no checkpoint selection is performed.

%% file: sections/07_results.tex
\section{RESULTS}\label{sec:results}

\subsection{Overall Performance}
Table~\ref{tab:results} reports the final return and success rate of each agent on each task. \ourmethod\ obtains the highest mean return of the four agents on all seven tasks, with less than a third of the interaction budget of the model-free agents. Its intervals are wide on some tasks because of individual weaker runs, but none of its 35 runs falls below the hold policy. HyAR is competitive on TT-1 to TT-3, where its runs are consistent; on these three levels, it also has the higher success rate (98\%, 95\%, and 94\% versus 85\%, 91\%, and 79\% for \ourmethod) and tighter intervals, and the return advantage of \ourmethod\ there, 4 to 5 points, is not significant. HyAR fails on AC with all five seeds and is inconsistent across seeds on HC, TT-4, and TT-5. P-DQN exceeds the hold policy on all tasks except TT-1 and TT-3, where it stays at or below that level, but remains far below the expert supervisor. H-PPO stays close to or below the hold level on every task.

\begin{table*}[t]
\caption{Final Evaluation Return (0--100) on 100 Fixed Scenarios: Mean $\pm$ 95\% Interval Over Five Seeds, Success Rate in Parentheses. Model-Free Agents Trained for $10^6$ Steps, \ourmethod\ for $3\times10^5$. Bold: Highest Mean Among the Learning Agents; Significance of the Differences in Section~\ref{sec:results}-A}
\label{tab:results}
\tablefont
\setlength{\tabcolsep}{2pt}
\begin{tabular*}{\textwidth}{@{\extracolsep{\fill}}lccccccc@{}}
\hline
Agent & HC & AC & TT-1 & TT-2 & TT-3 & TT-4 & TT-5 \\
\hline
P-DQN & 41.3$\pm$10.2 (20\%) & 50.2$\pm$22.5 (40\%) & 54.4$\pm$24.2 (43\%) & 51.7$\pm$8.9 (37\%) & 25.6$\pm$16.2 (6\%) & 35.9$\pm$11.9 (22\%) & 21.8$\pm$5.7 (5\%) \\
H-PPO & 22.6$\pm$2.7 (0\%) & 17.2$\pm$2.9 (0\%) & 24.5$\pm$6.2 (0\%) & 21.4$\pm$4.1 (0\%) & 17.8$\pm$3.2 (0\%) & 17.7$\pm$5.1 (0\%) & 13.1$\pm$4.5 (0\%) \\
HyAR & 55.8$\pm$36.6 (53\%) & 16.3$\pm$7.0 (0\%) & 79.5$\pm$3.3 (98\%) & 73.8$\pm$7.2 (95\%) & 75.4$\pm$3.0 (94\%) & 56.0$\pm$33.8 (71\%) & 37.2$\pm$31.4 (33\%) \\
\ourmethod & \textbf{87.3}$\pm$2.5 (99\%) & \textbf{70.0}$\pm$18.0 (69\%) & \textbf{83.8}$\pm$14.1 (85\%) & \textbf{78.8}$\pm$9.7 (91\%) & \textbf{80.0}$\pm$19.4 (79\%) & \textbf{67.8}$\pm$17.5 (76\%) & \textbf{64.9}$\pm$11.6 (70\%) \\
\hline
Expert & 72.9 (100\%) & 76.9 (100\%) & 89.1 (100\%) & 85.6 (100\%) & 86.0 (100\%) & 78.8 (98\%) & 62.2 (75\%) \\
Hold & 33.9 (0\%) & 33.1 (0\%) & 56.2 (39\%) & 31.0 (4\%) & 25.0 (0\%) & 15.9 (0\%) & 9.5 (0\%) \\
Random & 16.0 (0\%) & 11.5 (0\%) & 15.9 (0\%) & 11.9 (0\%) & 9.0 (0\%) & 8.2 (0\%) & 5.8 (0\%) \\
\hline
\end{tabular*}
\end{table*}

\begin{figure}[t]
\centering
\includegraphics[width=\columnwidth]{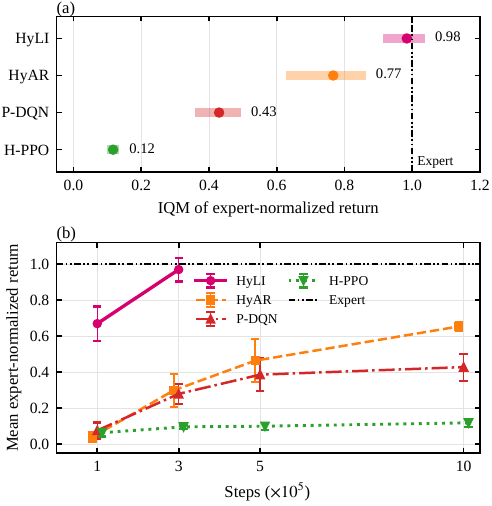}
\caption{(a) IQM of the expert-normalized return over seven tasks and five seeds, with 95\% stratified bootstrap intervals (0: random policy, 1: expert supervisor). (b) Mean expert-normalized return at intermediate checkpoints on the same 100 scenarios, with 95\% intervals over seeds.}
\label{fig:aggregate}
\end{figure}

Fig.~\ref{fig:aggregate}(a) aggregates the seven tasks. On the expert-normalized scale, \ourmethod\ reaches an IQM of 0.98 [0.92, 1.04], i.e., the level of the expert supervisor, followed by HyAR with 0.77 [0.63, 0.86], P-DQN with 0.43 [0.36, 0.49], and H-PPO with 0.12 [0.10, 0.13]. The probability that a run of \ourmethod\ outperforms a run of another agent on the same task is 0.79 [0.67, 0.90] against HyAR, 0.97 [0.91, 1.00] against P-DQN, and 1.00 against H-PPO. Per task, the improvement is significant against H-PPO on all seven tasks and against P-DQN on five, all except AC and TT-1 (Holm-corrected $p<0.05$). Against HyAR it is significant only on AC: the large seed variance of HyAR leaves five seeds insufficient to resolve the other per-task differences, although the aggregate advantage is clear.

\begin{figure*}[t]
\centering
\includegraphics[width=\textwidth]{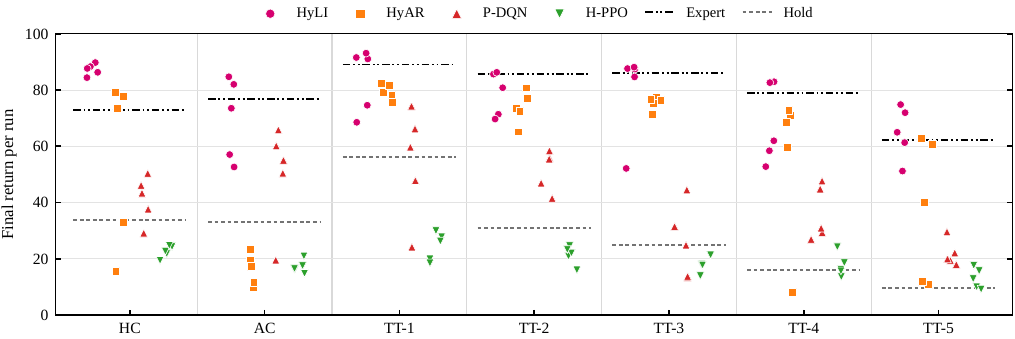}
\caption{Final return of every training run on each task (mean over the 100 evaluation scenarios; five runs per agent and task). The black dash-dot-dotted and gray dashed lines mark the returns of the expert supervisor and the hold policy, respectively; a run below the hold policy is counted as failed.}
\label{fig:seeds}
\end{figure*}

Reliability differs between the agents more than the means suggest (Fig.~\ref{fig:seeds}). No run of \ourmethod\ fails, whereas 8 of the 35 HyAR runs, 7 of the P-DQN runs, and 28 of the H-PPO runs end below the hold policy. The failures of HyAR are concentrated on AC, where all five runs fail, and on HC and TT-4, where one or two runs fail while the others perform well; in addition, two of its TT-5 runs end barely above the hold level. The spread of \ourmethod, in contrast, comes from individual runs that are weaker but still at least 12 points above the hold level. For a supervisor that must work after every training run, and not only on average, this is the most relevant difference between the agents.

\subsection{Sample Efficiency}
\begin{figure*}[t]
\centering
\includegraphics[width=\textwidth]{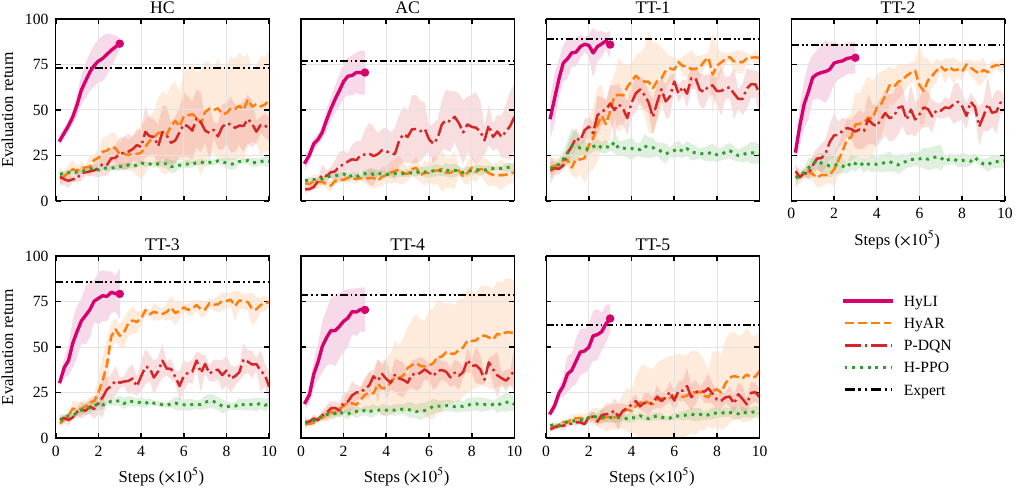}
\caption{Evaluation return versus environment steps on the seven tasks: periodic evaluation on ten fixed scenarios every $2\times10^4$ steps, mean and one standard deviation over five seeds, smoothed with an exponential moving average (weight 0.3 on the previous value). The black dash-dot-dotted line marks the return of the expert supervisor on the final 100-scenario set; dots mark the end of the \ourmethod\ budget.}
\label{fig:curves}
\end{figure*}

\ourmethod\ needs 5 to 12 times fewer environment interactions than the model-free agents (Figs.~\ref{fig:aggregate}(b) and~\ref{fig:curves}). After $10^5$ steps, its mean normalized return is 0.67, about the mean that HyAR reaches after $10^6$ steps (0.65), whereas the model-free agents are still between 0.04 and 0.08 at $10^5$ steps. In the periodic evaluations, the return of \ourmethod\ stays above the final return of the best model-free agent from $0.8$ to $2.0\times10^5$ steps on, depending on the task, i.e., after 5 to 12 times fewer interactions. The two figures measure different things: the first compares the mean normalized return over all tasks at a fixed budget, and the second the point on each task after which \ourmethod\ stays ahead. Between $2\times10^5$ and $3\times10^5$ steps, its mean evaluation return changes by less than 3 points on AC and TT-1 to TT-3 and still rises on HC, TT-4, and TT-5, by 9, 5, and 16 points. Neither \ourmethod\ on these three tasks nor HyAR (Fig.~\ref{fig:aggregate}(b)) has converged at the end of its budget.

\subsection{Scaling With Task Difficulty}
The tracking levels separate the agents more clearly than the set-point tasks (Table~\ref{tab:results}). From TT-1 to TT-5, the success rate of HyAR falls from 98\% to 33\%, that of P-DQN from 43\% to 5\%, and that of the expert supervisor from 100\% to 75\%, whereas that of \ourmethod\ stays between 70\% and 91\%. Because the success thresholds and episode lengths differ between the levels, these rates are only approximately comparable across levels, and the nominal difficulty is not strictly monotone; for example, TT-3 has smaller initial altitude differences than TT-2. On TT-5, the return of \ourmethod\ is not significantly different from that of the expert supervisor (64.9 versus 62.2; two-sided Wilcoxon signed-rank test over the 100 scenarios on seed-averaged returns, which compares the two policies scenario by scenario, $p=0.89$). The early terminations in Table~\ref{tab:term} show how the model-free agents break down on the harder levels: on TT-3 to TT-5, P-DQN and H-PPO end 44\% to 75\% of the episodes early, mostly by losing the target, and HyAR ends 20\% to 27\% of the TT-4 and TT-5 episodes early.

\begin{table}[t]
\caption{Early Terminations (\% of Episodes)}
\label{tab:term}
\tablefont
\setlength{\tabcolsep}{2.5pt}
\begin{tabular*}{\columnwidth}{@{\extracolsep{\fill}}lccccccc@{}}
\hline
Agent & HC & AC & TT-1 & TT-2 & TT-3 & TT-4 & TT-5 \\
\hline
P-DQN & 13.0 & 8.0 & 14.6 & 23.8 & 75.2 & 43.8 & 59.0 \\
H-PPO & 9.6 & 4.6 & 33.4 & 38.2 & 59.2 & 52.8 & 56.0 \\
HyAR & 0.0 & 3.6 & 0.0 & 0.0 & 0.6 & 20.0 & 27.2 \\
\ourmethod & 0.0 & 0.0 & 4.4 & 0.2 & 0.0 & 7.8 & 4.0 \\
\hline
Expert & 0.0 & 0.0 & 0.0 & 0.0 & 0.0 & 0.0 & 1.0 \\
\hline
\end{tabular*}
\end{table}

\subsection{Comparison With the Expert Supervisor}
\ourmethod\ matches the expert supervisor in aggregate but not uniformly. On HC it is better in all 100 scenarios, by 14.4 points on average. On AC and TT-1 to TT-4, its seed-averaged return is 5 to 11 points lower, although 12 of its 25 individual runs on these tasks exceed the return of the expert supervisor (20 of all 35 runs, including all five on HC). The task metrics in Table~\ref{tab:rule} show where the differences come from. In HC, \ourmethod\ settles three times faster and ends closer to the commanded heading, but holds the secondary altitude channel less tightly. The expert supervisor limits the bank angle to $45^\circ$ and thereby its turn rate to about $2.4$ to $3.5^\circ$/s in the airspeed range of HC, whereas \ourmethod\ has learned to use steeper turns without such a limit. In AC, both settle after about 25~s. In the tracking tasks, \ourmethod\ points at the target more accurately than the expert supervisor at every level (nearly equally on TT-2), with less than half of the expert supervisor's off-boresight angle on TT-3 and TT-5, but its range error is 1.3 to 2.9 times larger. Together, these metrics suggest that leaving the range band, rather than losing the line of sight, accounts for most of its lower in-track fraction on TT-1 to TT-4. Its early terminations are almost all close approaches to the target below 200~m (7.4\% of the episodes on TT-4), a condition that the expert supervisor never reaches; the single early termination of the expert supervisor, on TT-5, is a lost target. On TT-5, \ourmethod\ has the higher mean in-track fraction but the lower success rate, because fewer of its episodes reach the 50\% threshold (71\% versus 75\%) and more of them end early (4\% versus 1\%).

\begin{table}[t]
\caption{Task Metrics of \ourmethod\ and the Expert on the 100 Scenarios (\ourmethod\ Pooled Over Seeds). Set-Point Metrics Are Medians; the Settling Time Is the Time After Which the Tolerance Condition Holds Until the End of the Episode. Episodes That Do Not End in Tolerance Count With the Episode Duration. Tracking Metrics Are Means}
\label{tab:rule}
\tablefont
\setlength{\tabcolsep}{2pt}
\begin{tabular*}{\columnwidth}{@{\extracolsep{\fill}}lcccccc@{}}
\hline
 & \multicolumn{2}{c}{Settling time (s)} & \multicolumn{2}{c}{Final $|e_\psi|$ ($^\circ$)} & \multicolumn{2}{c}{Final $|e_h|$ (m)} \\
 & \ourmethod & Expert & \ourmethod & Expert & \ourmethod & Expert \\
\hline
HC & 7.4 & 22.1 & 0.25 & 1.71 & 7.2 & 2.2 \\
AC & 26.0 & 24.8 & 0.37 & 0.44 & 7.7 & 3.5 \\
\hline
 & \multicolumn{2}{c}{$\chi$ ($^\circ$)} & \multicolumn{2}{c}{$|R-R_{\mathrm{d}}|$ (m)} & \multicolumn{2}{c}{In-track fraction} \\
 & \ourmethod & Expert & \ourmethod & Expert & \ourmethod & Expert \\
\hline
TT-1 & 2.6 & 3.2 & 259 & 141 & 0.84 & 0.94 \\
TT-2 & 3.8 & 4.0 & 281 & 160 & 0.81 & 0.91 \\
TT-3 & 1.6 & 3.6 & 399 & 136 & 0.76 & 0.90 \\
TT-4 & 5.5 & 6.9 & 364 & 169 & 0.68 & 0.84 \\
TT-5 & 5.3 & 13.6 & 402 & 312 & 0.64 & 0.59 \\
\hline
\end{tabular*}
\end{table}

\subsection{Learned Mode Usage}
\begin{figure*}[t]
\centering
\includegraphics[width=\textwidth]{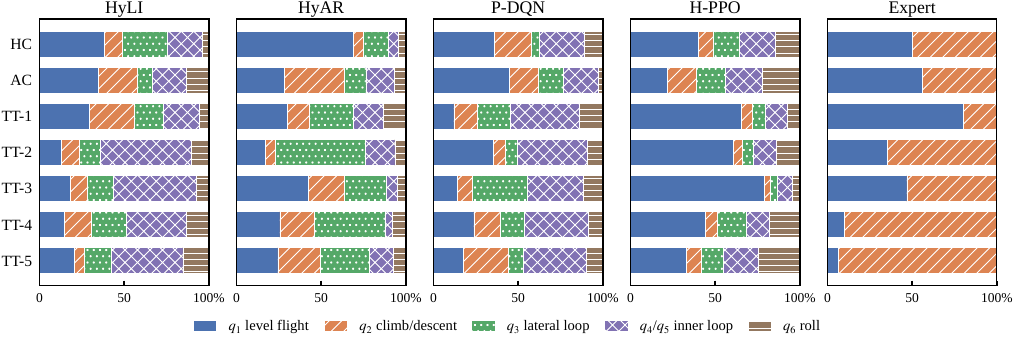}
\caption{Fraction of decisions per controller on each task; $\mode{4}$ and $\mode{5}$ activate the same controller and are shown together. Learning agents pooled over five seeds and the 100 evaluation scenarios.}
\label{fig:modes}
\end{figure*}

The expert supervisor uses only $\mode{1}$ and $\mode{2}$. The mode selection of \ourmethod\ depends on the task (Fig.~\ref{fig:modes}, in which $\mode{4}$ and $\mode{5}$ are shown together because they activate the same controller). Even in HC and AC, which the expert supervisor solves with $\mode{1}$ and $\mode{2}$ alone, \ourmethod\ uses all five controllers; $\mode{1}$ is the most frequent there, with 35\% to 38\% of the decisions. On the tracking levels, the controller with direct access to the inner-loop references (Section~\ref{sec:bank}) takes a large share: $\mode{4}$ or $\mode{5}$ is selected in 35\% to 54\% of the decisions on TT-2 to TT-5, compared with about 20\% on HC, AC, and TT-1. Because the tracking tasks do not require near-vertical flight, \ourmethod\ uses these modes beyond the singular regime for which they were included: the direct access to the inner-loop references serves as a fast channel that bypasses the outer-loop time constants, and Remark~\ref{prop:tracking} does not cover these decisions. HyAR relies mostly on $\mode{1}$ to $\mode{3}$ (81\% of its decisions), and H-PPO selects $\mode{1}$ in 49\% of its decisions and in up to 79\% on TT-3. P-DQN also spreads its decisions over all five controllers and selects $\mode{4}$ or $\mode{5}$ as often as \ourmethod\ over all tasks (34.0\% versus 34.5\%), but at a much lower return. Because two of the six discrete actions activate this controller, a uniform choice already selects it in one third of the decisions, so the shares alone are not informative; the use of the inner-loop modes alone therefore does not explain the performance of \ourmethod, which depends on selecting them together with suitable references. No learning agent discovers the simple two-mode sequence that suffices for HC and AC. The mode usage and switching rate of H-PPO are measured with its released test routine, which samples the mode, and therefore include sampling noise.

\subsection{Switching Behavior and Mode-Holding Time}
\ourmethod\ changes its discrete action 169 to 213 times per minute, i.e., at roughly two of every three decisions, which corresponds to a mean holding time of the action of 0.28 to 0.35~s. The expert supervisor switches 1 to 4 times per minute, HyAR 35 to 116 times, P-DQN 30 to 85 times, and H-PPO 64 to 212 times. These rates count changes of the discrete action. Because $\mode{4}$ and $\mode{5}$ activate the same controller, a change between them is counted although the active controller does not change. Discounting every possible such change gives lower bounds on the rate of controller switches: 103 to 201 per minute for \ourmethod, 34 to 108 for HyAR, 19 to 47 for P-DQN, and 46 to 162 for H-PPO. \ourmethod\ thus holds a controller for at most 0.3 to 0.6~s on average, which is shorter than the guideline $\tau_{\mathrm{dw}} = 4\max_i\tau_i$ of Remark~\ref{rem:switching} for any outer-loop time constant above 0.15~s. A high switching rate alone does not make a good supervisor, as H-PPO shows. For \ourmethod, the runs that switch more often also tend to obtain higher returns on the tracking tasks; with five runs per task, this association between runs is only indicative, and the holding-time test below examines the role of switching directly.

\begin{figure}[t]
\centering
\includegraphics[width=\columnwidth]{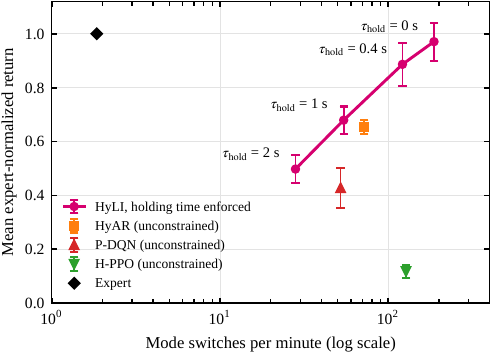}
\caption{Mean expert-normalized return versus mode switches per minute. \ourmethod\ with a minimum mode-holding time $\tau_{\mathrm{hold}}\in\{0, 0.4, 1, 2\}$~s enforced at evaluation; model-free agents and the expert supervisor without a holding-time constraint. Error bars are 95\% intervals over five seeds.}
\label{fig:dwell}
\end{figure}

To quantify how much of the switching is needed, all 35 policies of \ourmethod\ were re-evaluated with a minimum mode-holding time $\tau_{\mathrm{hold}}$ enforced at evaluation time. A mode change proposed less than $\tau_{\mathrm{hold}}$ after the previous one is rejected, and the current mode continues with the parameters that the actor produces for it; the recurrent state of the world model is advanced with the executed action, and no parameters are updated. The filter also rejects changes between $\mode{4}$ and $\mode{5}$, which do not change the controller, and is therefore stricter than a holding-time constraint on the controller itself. All values of $\tau_{\mathrm{hold}}$ use the same scenarios and random streams. Enforcing the holding time is costly (Fig.~\ref{fig:dwell}):
\begin{itemize}
\item with $\tau_{\mathrm{hold}} = 0.4$~s, switching drops from 187 to 121 per minute and the return by 5.5 points (normalized 0.97 to 0.89), a return that still exceeds that of every unconstrained model-free agent;
\item with $\tau_{\mathrm{hold}} = 1$~s (54 switches per minute), the return drops by 18.7 points, to the level of HyAR;
\item with $\tau_{\mathrm{hold}} = 2$~s, it drops by 30.7 points.
\end{itemize}
Table~\ref{tab:dwell} gives the results per task. HC and TT-5 are the most sensitive tasks: with $\tau_{\mathrm{hold}} = 1$~s, their returns drop by 28 and 30 points and their success rates fall below 20\%, whereas the other tasks lose 12 to 17 points. On TT-5, close approaches below 200~m rise from 4\% to 13\% of the episodes at $\tau_{\mathrm{hold}} = 1$~s. With $\tau_{\mathrm{hold}} = 0.4$~s, TT-1 to TT-4 lose only 2.7 to 5.2 points, and HC, AC, and TT-5 lose 7 to 9 points. Because the policy never experienced the constraint in training, these numbers bound the cost of enforcing it after training, not the cost of a constraint learned during training. They also do not separate the value of switching from a distribution shift: when a change is rejected, the parameter head of the current mode acts in states in which the policy would not have selected that mode, and in which this head was therefore rarely trained. A holding-time requirement should thus be part of training rather than a filter applied afterward.

\begin{table}[t]
\caption{Return (Success Rate) of \ourmethod\ With a Minimum Mode-Holding Time $\tau_{\mathrm{hold}}$ Enforced at Evaluation: Mean Over Five Seeds on the 100 Scenarios. The Column $\tau_{\mathrm{hold}}=0$ Repeats the Evaluation of Table~\ref{tab:results} With the Random Streams of This Test and Differs From It by at Most 0.7 Points Because the Stochastic Latent of the World Model Is Sampled}
\label{tab:dwell}
\tablefont
\setlength{\tabcolsep}{1.5pt}
\begin{tabular*}{\columnwidth}{@{\extracolsep{\fill}}lcccc@{}}
\hline
Task & $\tau_{\mathrm{hold}}=0$ & 0.4~s & 1~s & 2~s \\
\hline
HC & 87.2 (99\%) & 80.6 (90\%) & 59.0 (19\%) & 44.6 (1\%) \\
AC & 70.7 (70\%) & 61.4 (47\%) & 53.8 (22\%) & 42.4 (2\%) \\
TT-1 & 84.1 (87\%) & 80.3 (76\%) & 71.4 (60\%) & 62.3 (45\%) \\
TT-2 & 78.5 (90\%) & 73.3 (78\%) & 61.2 (43\%) & 54.8 (29\%) \\
TT-3 & 80.0 (79\%) & 76.7 (76\%) & 65.9 (53\%) & 49.7 (27\%) \\
TT-4 & 67.2 (75\%) & 64.5 (70\%) & 55.2 (51\%) & 40.9 (27\%) \\
TT-5 & 64.9 (72\%) & 57.6 (60\%) & 35.3 (15\%) & 22.7 (1\%) \\
\hline
Switches/min & 187 & 121 & 54 & 28 \\
\hline
\end{tabular*}
\end{table}

\subsection{Ablations}\label{sec:ablations}
\emph{Observation standardization (preliminary):} In a single-seed pilot of \ourmethod\ (seed 42, $3\times10^5$ steps), standardization raised the return from 43.9 to 86.3 on HC, from 33.8 to 52.6 on AC, and from 35.3 to 58.4 on TT-4. With inputs scaled only to $[0,1]$, the tolerance bands occupy 1\% to 8\% of the range of the corresponding error inputs (for example, $\pm 30$~m within the $\pm 3000$~m range of the altitude-error input) and are hard to resolve. For H-PPO, standardization made no difference (mean return over the seven tasks 19.2 with and 18.7 without).

\emph{Parameter head (preliminary):} Replacing the per-mode parameter heads of \ourmethod\ either with a shared trunk that has one output per mode or with a single head conditioned on the mode did not change the return significantly (Table~\ref{tab:head}; Wilcoxon $p\ge 0.57$ over the nine paired seed--task results). With three seeds and intervals of up to $\pm 52$ points, however, the ablation cannot exclude moderate effects, such as the lower return of the mode-conditioned head on TT-4. On HC and AC, the mode-conditioned head reduced the switching rate by 29\% to 43\% without a significant change in return, which makes it a candidate for combining with a holding-time constraint.

\begin{table}[t]
\caption{Preliminary Parameter-Head Ablation of \ourmethod\ (Seeds 42, 1, 2; $3\times10^5$ Steps): Return Mean $\pm$ 95\% Interval, Switches per Minute in Parentheses. The Per-Mode Heads Are the Main Runs of These Seeds}
\label{tab:head}
\tablefont
\setlength{\tabcolsep}{2pt}
\begin{tabular*}{\columnwidth}{@{\extracolsep{\fill}}lccc@{}}
\hline
 & Per-mode heads & Shared trunk & Mode-conditioned \\
\hline
HC & 88.1$\pm$4.3 (207) & 76.2$\pm$51.8 (213) & 88.8$\pm$2.6 (118) \\
AC & 63.9$\pm$39.4 (160) & 69.2$\pm$36.6 (168) & 68.5$\pm$5.0 (113) \\
TT-4 & 64.7$\pm$39.9 (184) & 64.8$\pm$38.4 (191) & 53.4$\pm$43.7 (146) \\
Mean & 72.3 & 70.1 & 70.2 \\
\hline
\end{tabular*}
\end{table}

\subsection{Computational Cost}
With two runs sharing one GPU, \ourmethod\ trained at about 3 environment steps per second on an otherwise idle workstation (about 28~h per run of $3\times10^5$ steps); the median wall-clock time of a run was 40~h (18 to 131~h, depending on how many runs shared the workstation). The model-free agents ran six at a time on one workstation, with median wall-clock times of 10~h (HyAR), 7~h (P-DQN), and 4~h (H-PPO) per run of $10^6$ steps. \ourmethod\ thus needs fewer environment interactions but more computation per interaction: in this study, the learner rather than the simulator is the bottleneck, and a run of \ourmethod\ takes 4 to 10 times longer in wall-clock time despite 3.3 times fewer interactions. The interaction advantage matters when samples are expensive: in real-time piloted or hardware-in-the-loop simulation, $3\times10^5$ decisions correspond to 16.7~h of flight time and $10^6$ decisions to 55.6~h. At deployment, every agent requires one forward pass of its policy per decision. The evaluation of a \ourmethod\ policy on 100 episodes (about $4\times10^4$ decisions) took about 10~min including the simulation, i.e., less than 20~ms per decision, well within the decision period of 0.2~s.

%% file: sections/08_discussion.tex
\section{DISCUSSION}\label{sec:discussion}

The results support three conclusions. First, a learned supervisor acting on a fixed set of autopilot modes can reach the performance of the expert supervisor without hand-designed switching rules, although domain knowledge still enters through the reward, the observation, and the mode set: \ourmethod\ matches the expert supervisor in aggregate, exceeds it on HC, and keeps its success rate between 70\% and 91\% on all tracking levels. Second, \ourmethod\ needs 5 to 12 times fewer interactions than the best model-free agent and is reliable across seeds: all of its runs exceed the hold policy, whereas the off-policy model-free agents depend strongly on the seed. HyAR shows that a learned latent action representation is effective when the task is well conditioned, as on TT-1 to TT-3, but with its published hyperparameters it is unreliable across seeds on the set-point tasks and on the most demanding tracking levels. H-PPO, which selects $\mode{1}$ in about half of its decisions, does not learn a useful policy within the budget with its published hyperparameters. Third, the supervisor uses all five controllers: the controller with direct access to the inner-loop references ($\mode{4}$ and $\mode{5}$), which the expert supervisor never selects, carries 35\% to 54\% of the decisions of \ourmethod\ on TT-2 to TT-5. Because P-DQN also uses these modes without reaching a comparable return, the benefit lies in selecting them together with suitable references, which \ourmethod\ learns within its smaller interaction budget.

The comparison with the expert supervisor also identifies where the learned policy can be improved further. It points at the target more accurately but keeps the range less tightly, and 4\% to 7\% of its episodes on TT-1, TT-4, and TT-5 end with a close approach below 200~m. The reward weights the off-boresight angle more heavily than the range error, and it contains no explicit penalty for a close approach; a minimum-range constraint or a terminal penalty would make the trade-off explicit.

Several limitations should be noted. First, \ourmethod\ switches controllers far more often than the guideline $\tau_{\mathrm{dw}}$ of Remark~\ref{rem:switching} allows, and enforcing a holding time on the trained policies reduces their return; whether a policy trained under the constraint recovers this loss remains open. A holding-time constraint or a switching cost must therefore enter training, for example through a mode mask that depends on the time since the last switch or a deliberation cost as in~\cite{harb2018waiting}. The mode-conditioned parameter head, which already reduces switching without a significant change in return, is a natural starting point. Second, all results are obtained in simulation; although the FDM is of high fidelity and the autopilot acts through the inner loop of the aircraft model, pilot-in-the-loop and hardware-in-the-loop evaluations are needed before flight testing. Moreover, the target is a kinematic model rather than a second aircraft, and no wind, turbulence, sensor noise, or model mismatch was considered. Third, the stability of the individual autopilot loops has been verified in simulation, and the behavior within a mode has been characterized under Assumptions~\ref{as:timescale} and~\ref{as:validity}; a Lyapunov-based guarantee for the complete switched cascade remains open. The frequency with which the learned supervisors leave the validity region was not measured, nor were load-factor peaks, saturation of $\Delta n_{z,\mathrm{cmd}}$, angle-of-attack excursions, or control-surface activity under frequent switching assessed. Fourth, the pitch-attitude law relies on a wind-axis approximation that is valid for small angles of attack, the flight-path-angle law is discontinuous when the bank angle crosses $\pm 90^\circ$ in $\mode{2}$ and $\mode{6}$, and the outer loops lose validity near $\theta = \pm 90^\circ$; the latter is handled by giving the supervisor direct access to the inner-loop references in $\mode{4}$ and $\mode{5}$, which, in turn, places the responsibility for the agile phases on the learned policy. Fifth, all algorithms were run with their published or default hyperparameters without tuning for this benchmark, and DLPA could not be included because of its computational cost. Finally, \ourmethod\ was evaluated in its base configuration; whether the counterfactual mode evaluation of~\cite{cilan2026latent}, which gives every mode a learning signal at every imagined state, also improves the reliability or the switching behavior on these dense-reward tasks remains to be tested.

%% file: sections/09_conclusion.tex
\section{CONCLUSION}\label{sec:conclusion}

This article cast supervisory aircraft maneuvering as a PAMDP over the modes of an NDI multimodal autopilot and evaluated model-free and model-based parameterized-action RL algorithms from the literature on a seven-task suite built on a high-fidelity jet trainer model. The model-based agent \ourmethod\ reached the aggregate level of the hand-designed expert supervisor and exceeded it on heading control, with 30\% of the interaction budget of the model-free agents. All of its runs exceeded the hold policy, and it used the inner-loop modes of the autopilot on the demanding tracking tasks, whereas the model-free agents were either seed-dependent or did not learn a useful policy within the budget. The analysis of the learned switching behavior showed that the supervisor relies on frequent controller switching, which motivates holding-time constraints during training. Future work will incorporate a minimum holding time and a minimum-range constraint into training, extend the task set to complete aerobatic maneuvers, evaluate the supervisor in pilot-in-the-loop simulation, and investigate formal guarantees for the switched closed loop.

%% file: sections/10_appendix.tex
\section*{APPENDIX}
\setcounter{equation}{0}
\renewcommand{\theequation}{A\arabic{equation}}

\subsection*{A. Outer-Loop Autopilot Laws}

\textit{1) Bank-Angle Singularity Protection:} The laws~\eqref{eq:gamma_law} and~\eqref{eq:theta_law} divide by the cosine of the bank angle. To avoid division by zero, the protected value
\begin{equation}
\cphis =
\begin{cases}
\cos\phi, & |\cos\phi| > 0.1,\\
0.1, & 0 \le \cos\phi \le 0.1,\\
-0.1, & -0.1 \le \cos\phi < 0,
\end{cases}
\label{eq:cphi_safe}
\end{equation}
is used. It preserves the sign of $\cos\phi$, which is the source of the discontinuity of~\eqref{eq:gamma_law} at $|\phi| = 90^\circ$ discussed in Remark~\ref{rem:switching}.

\textit{2) Pitch-Attitude Autopilot:} For symmetric flight ($\beta\approx 0$), the acceleration normal to the velocity vector satisfies $V(q - \dot{\alpha}) = g\,(n_z - \cos\gamma\cos\mu)$, with $\mu$ the bank angle about the velocity vector; for small angles of attack, $\cos\gamma\cos\mu \approx \cos\theta\cos\phi$. The desired pitch-attitude dynamics are $\dot{\theta}_{\mathrm{cmd}} = \mathrm{PID}(\theta_{\mathrm{ref}} - \theta)$, and inverting the Euler kinematics $\dot{\theta} = q\cos\phi - r\sin\phi$ gives~\eqref{eq:theta_law}. Substituting $q_{\mathrm{cmd}}$ yields the load-factor increment
\begin{equation}
\Delta n_{z,\mathrm{cmd}} = \sat_{[-4,\,7]}\!\left(\frac{V}{g}\bigl(q_{\mathrm{cmd}} - \dot{\alpha}\bigr) + \cos\theta\cos\phi - 1\right),
\label{eq:theta_full}
\end{equation}
where $\dot{\alpha}$ is evaluated from the measured state. In a level coordinated turn ($\dot{\theta}_{\mathrm{cmd}} = 0$, $\theta \approx 0$, $\dot{\alpha} = 0$), the turn rate $\Omega = g\tan\phi/V$ gives $q_{\mathrm{cmd}} = \Omega\sin\phi$, and~\eqref{eq:theta_full} yields $n_z = 1/\cos\phi$, the load factor of the turn.

\textit{3) Roll-Attitude and Heading Autopilots:} The bank-angle command is
\begin{equation}
\phi_{\mathrm{des}} =
\begin{cases}
\phi_{\mathrm{cmd}}, & \mode{1},\ \mode{2},\\
\phi_{\mathrm{hdg}} = \arctan\!\bigl(V\dot{\psi}_{\mathrm{des}}/g\bigr), & \mode{3},
\end{cases}
\label{eq:phi_select}
\end{equation}
with $\dot{\psi}_{\mathrm{des}} = \wrap(\psi_{\mathrm{ref}} - \psi)/\tau_\psi$, where $\phi_{\mathrm{hdg}}$ follows from the coordinated-turn kinematics $\dot{\psi} = (g/V)\tan\phi$ with $\beta\approx 0$~\cite{stevens2015aircraft}. The desired roll dynamics $\dot{\phi}_{\mathrm{cmd}} = \mathrm{PI}\bigl(\wrap(\phi_{\mathrm{des}} - \phi)\bigr)$ are realized by solving $\dot{\phi} = p + (q\sin\phi + r\cos\phi)\tan\theta$ for $p$, which gives~\eqref{eq:roll_law}. The heading reference is generated from the modal input $\dot{\psi}_{\mathrm{ref}}$ by the integrator in~\eqref{eq:heading_law}, initialized with the measured heading at the entry of $\mode{3}$.

\textit{4) Speed Autopilot:} With $\beta\approx 0$, the force balance along the velocity vector is
\begin{equation}
m\dot{V} = T\cos\alpha - D - mg\sin\gamma,
\label{eq:speed_dyn}
\end{equation}
where the drag $D$ is evaluated from the aerodynamic model at the measured flight condition. The commanded acceleration and the required thrust are
\begin{align}
a_{\mathrm{cmd}} &= \sat_{[-10,\,10]}\!\left(\frac{V_{\mathrm{ref}} - V}{\tau_V}\right)\ \mathrm{m/s^2},
\label{eq:speed_acc}\\
T_{\mathrm{cmd}} &= \sat_{[T_{\min},\,T_{\max}]}\!\left(\frac{m\,a_{\mathrm{cmd}} + D + mg\sin\gamma}{\cos\alpha}\right).
\label{eq:speed_thrust}
\end{align}
The engine model maps the PLA and the flight condition to thrust, $T = f_{\mathrm{eng}}(\mathrm{PLA}, h, M)$, where $h$ is the altitude and $M$ the Mach number. Its numerical inverse provides the feedforward command $\mathrm{PLA}_{\mathrm{ff}} = f_{\mathrm{eng}}^{-1}(T_{\mathrm{cmd}}, h, M)$. An integrator with authority limited to $\pm 10^\circ$ of PLA removes the steady-state error $e_V = V_{\mathrm{ref}} - V$,
\begin{equation}
\mathrm{PLA}_{\mathrm{cmd}} = \mathrm{PLA}_{\mathrm{ff}} + \sat_{[-10,\,10]}\!\left(k_{I,V}\int e_V\,dt\right),
\label{eq:speed_pla}
\end{equation}
and the speed brake is deployed when $V_{\mathrm{ref}} < V$ to increase the deceleration.

\subsection*{B. Autopilot Limits}
Table~\ref{tab:ap_params} summarizes the limits and fixed parameters of the autopilot.

\begin{table}[h]
\caption{Autopilot Limits and Fixed Parameters}
\label{tab:ap_params}
\tablefont
\begin{tabular*}{\columnwidth}{@{\extracolsep{\fill}}lll@{}}
\hline
Quantity & Symbol & Value \\
\hline
Load-factor increment & $\Delta n_{z,\mathrm{cmd}}$ & $[-4,\,7]$~g \\
Commanded acceleration & $a_{\mathrm{cmd}}$ & $[-10,\,10]$~m/s$^2$ \\
Speed-integrator gain & $k_{I,V}$ & 5 \\
Speed-integrator authority & -- & $\pm 10^\circ$ PLA \\
Bank-angle protection threshold & -- & $|\cos\phi| = 0.1$ \\
Min. mode-holding time (guideline) & $\tau_{\mathrm{dw}}$ & $4\max_i\tau_i$ \\
Update rate & -- & 200~Hz \\
\hline
\end{tabular*}
\end{table}

\subsection*{C. Expert Supervisor}
The expert supervisor of Section~\ref{sec:setup} uses $\mode{1}$ and $\mode{2}$ only. It selects $\mode{2}$ when the errors are large and switches to $\mode{1}$ when they fall below the thresholds in Table~\ref{tab:rule_gains}; it returns to $\mode{2}$ when any error exceeds twice its threshold. In $\mode{2}$, the bank-angle command is proportional to the heading error (set-point tasks) or to the line-of-sight azimuth error with a feedforward of the target turn rate (tracking tasks), the flight-path-angle command is proportional to the altitude error, with a feedforward of the target flight-path angle in the tracking tasks, and the speed command is the commanded airspeed (set-point tasks) or the target speed corrected by the range error and range rate (tracking tasks). The supervisor uses only quantities contained in the observation of the learning agents.

\begin{table}[h]
\caption{Gains and Thresholds of the Expert Supervisor}
\label{tab:rule_gains}
\tablefont
\begin{tabular*}{\columnwidth}{@{\extracolsep{\fill}}lll@{}}
\hline
Quantity & Set-point & Tracking \\
\hline
Bank per heading / azimuth error & 2.5 & 4.0 \\
Bank limit & $45^\circ$ & $45^\circ$ \\
Flight-path angle per altitude error & $0.03^\circ$/m & $0.04^\circ$/m \\
Flight-path-angle limit & $10^\circ$ & $15^\circ$ \\
Speed per range error / range rate & -- & 0.1~s$^{-1}$ / 0.5 \\
Speed correction limit & -- & $\pm60$~m/s \\
Target turn-rate feedforward gain & -- & 1.0 \\
$\mode{1}$ thresholds: heading or azimuth error & $2^\circ$ & $3^\circ$ \\
$\mode{1}$ thresholds: altitude error & 8~m & 40~m \\
$\mode{1}$ thresholds: ownship $|\gamma|$ & $0.5^\circ$ & $1^\circ$ \\
$\mode{1}$ thresholds: target $|\gamma|$ / turn rate & -- & $1^\circ$ / $0.5^\circ$/s \\
\hline
\end{tabular*}
\end{table}